%% file: main.tex
\documentclass[lettersize, journal]{IEEEtran}

\usepackage[T1]{fontenc}      
\usepackage[utf8]{inputenc}   
\usepackage{textcomp}          
\usepackage{url}               
\usepackage{verbatim}          

\usepackage{amsmath}           
\usepackage{amsfonts}          
\usepackage{amssymb}           
\usepackage{mathrsfs}          

\usepackage{graphicx}          
\usepackage{subfigure}

\usepackage{booktabs}          
\usepackage{multirow}          
\usepackage{makecell}          
\usepackage{array}             
\usepackage{diagbox}           
\usepackage{tablefootnote}     
\usepackage{threeparttable}    

\usepackage{algorithm}         
\usepackage{algorithmic}       

\usepackage{balance}           
\usepackage{enumitem}          
\usepackage{color}             
\usepackage{xcolor}            
\usepackage{xspace}            
\usepackage{adjustbox}         
\usepackage{pifont}            
\usepackage{tikz}              
\usepackage{cite}              

\newcommand*{\circled}[1]{\lower.8ex\hbox{\tikz\draw (0pt, 0pt)%
    circle (.45em) node {\makebox[0.4em][c]{\small #1}};}}

\def\ie{\textit{i.e.}\xspace}

\def\etal{\textit{et al.}\xspace}
\def\etc{\textit{etc.}\xspace}

\def\eg{\textit{e.g.}\xspace}

\def\method{SplitFT\xspace}

\begin{document}

\title{\textit{\method}: Device-Server Pipeline Parallelism for Heterogeneity-Aware Split Federated Fine-Tuning}


\author{
    Yunming Liao~,
    Junhao Cheng,~
    Hongli Xu,~\IEEEmembership{Member,~IEEE,}~
    Yang Xu,~\IEEEmembership{Member,~IEEE}~
    \IEEEcompsocitemizethanks{
        \IEEEcompsocthanksitem 
Y. Liao, J. Cheng, H. Xu and Y. Xu are with the School of Computer Science and Technology, University of Science and Technology of China, Hefei, Anhui, China, 230027, and also with Suzhou Institute for Advanced Research, University of Science and Technology of China, Suzhou, Jiangsu, China, 215123. \protect E-mails: ymliao98@ustc.edu.cn, jhcheng01@mail.ustc.edu.cn, xuhongli@ustc.edu.cn, xuyangcs@ustc.edu.cn.
    }
}

\markboth{}%
{Cheng \MakeLowercase{\textit{et al.}}: CoASFL}


\maketitle

\begin{abstract}
\input{contents/abstract.tex}
\end{abstract}

\begin{IEEEkeywords}
Edge Intelligence, Split Federated Learning, Fine-Tuning LLMs, System Heterogeneity, Statistical Heterogeneity.
\end{IEEEkeywords}

\section{Introduction}\label{sec:intro}
\input{contents/intro_new.tex}
\section{Preliminary}\label{sec:prelim}

\input{contents/motivations.tex}


\section{System Design}\label{sec:design}
\input{contents/design.tex}

\section{Evaluation}\label{sec:evaluation}
\input{contents/experiment.tex}

\section{Related Work}\label{sec:relwork}
\input{contents/works.tex}
\section{Conclusion}\label{sec:conclusion}
\input{contents/conclusion.tex}


\balance

\bibliographystyle{IEEEtran}
\bibliography{contents/refs}

\end{document}

%% file: contents/abstract.tex
The resource and privacy constraints of edge devices make split federated fine-tuning a promising approach for adapting large language models (LLMs) to downstream tasks.
In conventional approaches, devices perform forward propagation and upload features to the server, which completes the remaining forward/backward propagation and returns gradients for the device's next backward pass.
This forward-backward dependency serializes device and server execution, increasing fine-tuning time.
To address this challenge, we propose \textit{\method}, a split federated fine-tuning framework that allows pipeline parallelism by removing on-device backward propagation in fine-tuning.
However, statistical heterogeneity skews feature distributions, while system heterogeneity leads to diverse generation rates that further amplify this skew.
\method adaptively adjusts the split layer to balance feature generation rates and employs feature patching to organize layer-specific features for effective fine-tuning.
By jointly optimizing the model splitting strategy and progressive feature patching mechanism, \method balances fine-tuning efficiency and model accuracy.
Extensive experiments on a physical testbed of 80 NVIDIA Jetson devices show that \method accelerates fine-tuning by 1.65$\times$–2.98$\times$ and improves model accuracy by 1.9\%–3.7\% over baselines under heterogeneous scenarios.

%% file: contents/intro_new.tex
While large language models (LLMs) such as GPT-4 \cite{openai2023gpt} and Llama2 \cite{touvron2023llama} excel at generic capabilities, providing customized services for distinct users often necessitates post-training, \eg, fine-tuning, on user-specific or domain-specific data \cite{vaswani2017attention, zhang2024sentiment, yuan2024mobile, anisuzzaman2025fine}. 
Centralizing users’ private data for this purpose raises significant privacy concerns \cite{mcmahan2017communication, ye2024asteroid, liu2026tackling}.
Federated fine-tuning for LLMs (FedLLM) \cite{lin2021fednlp, cai2023federated, xu2024fwdllm, woisetschlager2024federated, yao2025efficient} addresses this issue by keeping training data on devices and periodically aggregating local model updates at a parameter server (PS).
However, conventional FedLLM approaches require devices to fine-tune the entire LLM, imposing prohibitive memory, computation, and communication costs.
For instance, fine-tuning a regular 16-bit Llama2-7B model occupies about 98GB of GPU memory and generates 12GB of network traffic for each global synchronization \cite{smith2022using}.
Parameter-efficient fine-tuning (PEFT) \cite{houlsby2019parameter, hu2021lora, li2021prefix, karimi2021compacter, zaken2021bitfit, zhao2022reduce, zhang2023fedpetuning, liu2022p, dettmers2024qlora}, particularly low-rank adaptation (LoRA) \cite{hu2021lora}, alleviates these costs by updating only a small set of trainable low-rank matrices while keeping the pre-trained LLM frozen.
Compared to FedLLM, FedLoRA \cite{zhang2022federated, babakniya2023slora, bai2024federated, yan2024federa, wang2024flora, cho2023heterogeneous} consequently reduces the amount of trainable parameters to less than 1\% of the original model size and substantially lowers communication and memory requirements \cite{zhang2023lora, zhang2023adalora}.

Nevertheless, even with LoRA, storing the entire LLM remains challenging for resource-constrained devices.
Besides, given the confidentiality requirements in regulated domains such as medical informatics \cite{thirunavukarasu2023large}, financial systems \cite{wu2023bloomberggpt}, smart home \cite{lin2023pushing}, \etc, LLM providers prefer to protect the intellectual property of LLM architectures and parameters.
To this end, recent efforts \cite{lin2024splitlora, zhang2025splitllm, lin2025hsplitlora} integrate split federated learning \cite{pal2021server, thapa2022splitfed, han2021accelerating, liao2024parallelsfl, liao2023accelerating} into fine-tuning.
Specifically, as depicted in Figure 1(a), SplitLoRA \cite{lin2024splitlora} splits an entire LLM into two sub-LLMs, \ie, bottom LLM and top LLM, at the split layer.
The devices only load the bottom LLMs with associated bottom LoRA layers, while the top LLM and its LoRA layers are offloaded to the PS.
During fine-tuning, devices perform forward propagation (\circled{1}) and upload intermediate features to the server, which completes the remaining forward and backward propagation (\circled{2} and \circled{3}) and returns gradients for the next device backward pass (\circled{4}).



\begin{figure}[!t]
\centering
\includegraphics[width=1\columnwidth]{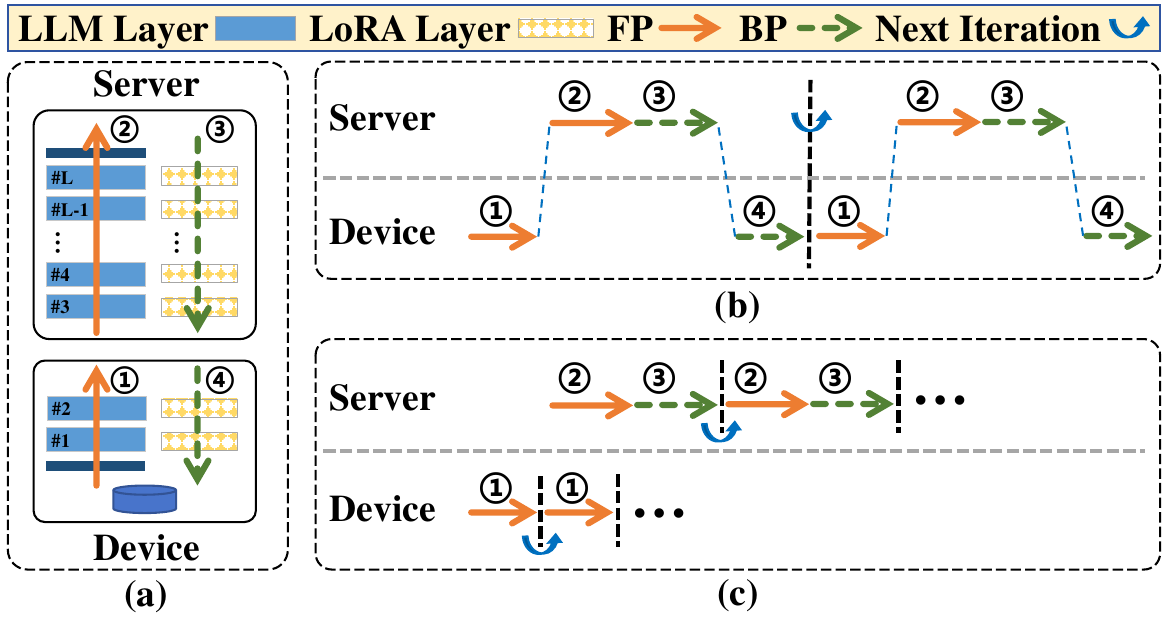}
\caption{(a) The diagram of fine-tuning with model splitting. (b) The sequential execution process in SplitLoRA. (c) The fine-tuning process of \method without on-device backward propagation.}
\label{fig:parallelism}
\vspace{-0.2cm}
\end{figure}

Generally, by Figure \ref{fig:parallelism}(b), the forward-backward dependency in existing split federated fine-tuning frameworks fundamentally serializes device and server execution, leading to substantial device idle time (potentially up to 50\% of the total duration) and prolonging fine-tuning.
This inefficiency stems from the need for on-device backward propagation (\circled{4}), which forces devices to wait for server-side gradients before starting the next iteration.
Breaking this dependency is feasible for LLM fine-tuning for two reasons.
Firstly, pre-trained LLMs exhibit strong generalization capabilities, meaning that fine-tuning only a subset of LoRA layers can achieve performance comparable to full fine-tuning \cite{zhang2023adaptive, guo2019spottune}. 
Secondly, empirical evidence demonstrates that LoRA layers closer to the output layer are more influential for downstream task adaptation than those near the input \cite{zhu2023pockengine, liu2025adaptive}.
Building on these insights, we propose \textit{\method}, a split federated fine-tuning framework that removes on-device backward propagation and enables pipeline parallelism.
Specifically, the devices in \method can perform forward propagation (\circled{1}) and generate features without interruption, as shown in Figure \ref{fig:parallelism}(c), thereby improving the parallelism of the device-server pipeline and drastically reducing overall fine-tuning latency.
However, \method introduces new challenges arising from system and statistical heterogeneity.
Firstly, system heterogeneity causes devices with different resource capabilities to generate features at varying rates, while statistical heterogeneity leads to skewed feature distributions \cite{liu2026tackling, lin2021fednlp, dettmers2024qlora}.
Secondly, the resulting imbalance in feature generation rates can further amplify the influence of data-skewed devices on server-side updates, leading to poor fine-tuning efficiency and model accuracy.
To address these challenges, \method adaptively adjusts the split layer for each device to balance feature generation rates and employs feature patching \cite{liao2024mergesfl} to organize layer-specific features for effective fine-tuning.
However, features from shallow (near the input) and deep (near the output) split layers are semantically and structurally misaligned, and thus cannot be directly patched at a single split layer as in \cite{liao2024mergesfl}, rendering feature patching ineffective.
Therefore, coupling adaptive splitting and feature patching is extremely difficult.

Given that features from shallow split layers can always be transformed into deep features via forward propagation, it is more likely that an IID feature sequence can be constructed at a deeper split layer.
Therefore, we propose progressive feature patching to gradually select features from multiple split layers to form a final IID mixed sequence.
In this way, LoRA layers between shallow and deep split layers are inevitably updated in an unbalanced manner with the increasing number of aggregated features.
To mitigate the imbalance, the disparity among split layers is expected to be constrained, which in turn prevents \method from fully leveraging the computing capacity of powerful devices, limiting overall fine-tuning efficiency.
Accordingly, it is necessary yet challenging to jointly optimize the model splitting strategy and the progressive feature patching mechanism to balance the trade-off between fine-tuning efficiency and model accuracy.
In a nutshell, our main contributions are as follows:
\begin{itemize}
    \item We propose a novel split federated fine-tuning framework, named \method, which removes on-device backward propagation and updates server-side layers via uninterruptedly uploaded features, thereby improving device-server pipeline parallelism.
    \item To address new challenges arising from heterogeneity issues, \method determines the optimal split layer for each device and the strategic feature selection for progressive feature patching, so as to improve fine-tuning efficiency and enhance final model accuracy.
    \item Extensive experiments are conducted on a physical platform with 80 NVIDIA Jetson devices.
    The experimental results demonstrate that \method can speed up fine-tuning by 1.65$\times$-2.98$\times$, and improve final LLM accuracy by 1.9\%-3.7\% under heterogeneous scenarios, compared to the baselines.
\end{itemize}

%% file: contents/motivations.tex
\subsection{Federated Fine-Tuning of LLMs}
\vspace{-0.05cm}
Parameter-efficient fine-tuning (PEFT) \cite{houlsby2019parameter, hu2021lora, li2021prefix, karimi2021compacter, zaken2021bitfit, zhao2022reduce, zhang2023fedpetuning, liu2022p} significantly reduces resource costs by fine-tuning only a small subset of parameters on the frozen pre-trained LLM for downstream tasks.
In this paper, we mainly focus on the more popular and common PEFT technique, \ie, low-rank adaptation (LoRA) \cite{hu2021lora}, while our proposed framework also accommodates other PEFT techniques such as Adapter Tuning \cite{houlsby2019parameter, karimi2021compacter}, Prefix-Tuning \cite{li2021prefix}, and PTuning \cite{liu2022p}.
Notably, LoRA can achieve competent performance by fine-tuning a few trainable parameters (less than 1\% of the pre-trained LLM parameters) without introducing additional inference latency.
Formally, for a pre-trained weight matrix $\mathcal{M} \in \mathbb{R}^{m \times q}$ ($m$ and $q$ are the dimension sizes of $\mathcal{M}$), LoRA injects a low-rank decomposition $\Delta \mathcal{M} = \mathcal{B}\mathcal{A}$ into each transformer layer of the LLM as the trainable parameters (denoted as LoRA layers).
Note that $\mathcal{B} \in \mathbb{R}^{m \times r}$ and $\mathcal{A} \in \mathbb{R}^{r \times q}$ are separately the projection-down matrix and the projection-up matrix, where $r$ denotes the rank of LoRA and is much smaller than both $m$ and $q$.
For a linear layer $y = \mathcal{M}x$, LoRA modifies the forward propagation as $y = \mathcal{M}x + \mathcal{B}\mathcal{A}x$, where $x$ and $y$ denote the input tensors and the output tensors, respectively.

In a distributed system with one PS and a set of $N$ devices, the federated fine-tuning with LoRA approaches (\eg, FedLoRA \cite{zhang2022federated}) collaboratively fine-tune LLMs through decentralized local updates across the participating devices.
The PS maintains a global LoRA-enhanced LLM $\boldsymbol{w} = \{\overline{\boldsymbol{w}}, \widetilde{\boldsymbol{w}}\}$, where $\overline{\boldsymbol{w}}$ and $\widetilde{\boldsymbol{w}}$ denote the frozen pre-trained LLM and the trainable LoRA layers, respectively.
The device $i$ possesses its local data $\mathbb{D}_i$ and fine-tunes a local LLM $\boldsymbol{w}_i = \{\overline{\boldsymbol{w}}, \widetilde{\boldsymbol{w}}_i\}$, in which $\widetilde{\boldsymbol{w}}_i$ is a replica of the global LoRA layers $\widetilde{\boldsymbol{w}}$.
The objective of FedLoRA is to find the optimal LoRA layers $\widetilde{\boldsymbol{w}}$ that minimize the global loss function $f(\boldsymbol{w})$ as:
\vspace{-0.2cm}
\begin{equation}\label{eq:loss_func}
    \min_{\boldsymbol{w} = \{\overline{\boldsymbol{w}}, \widetilde{\boldsymbol{w}} \}} f(\boldsymbol{w}) = \frac{1}{N} \sum_{i = 1}^{N} f_i(\boldsymbol{w}_i)
    \vspace{-0.2cm}
\end{equation}
where $f_i(\boldsymbol{w}_i) = \frac{1}{|\mathbb{D}_i|} \sum_{\xi_i \in \mathbb{D}_i} \ell(\boldsymbol{w}_i; \xi_i)$ is the loss function of the local LLM $\boldsymbol{w}_i$ on device $i$, and $\ell(\boldsymbol{w}_i; \xi_i)$ represents the loss over data samples $\xi_i$ on local dataset $\mathbb{D}_i$. 

During local fine-tuning in round $h$, device $i$ iteratively updates the LoRA layers through $T$ iterations, completing one pass over its local dataset \cite{lin2021fednlp, zhang2023fedpetuning, cai2022fedadapter}, to minimize the local objective function as follows:
\vspace{-0.2cm}
\begin{equation}
    \widetilde{\boldsymbol{w}}_i^{h+1} = \widetilde{\boldsymbol{w}}_i^{h} - \eta \cdot \sum_{k = 1}^{T}  \widetilde{\nabla} f_i(\widetilde{\boldsymbol{w}}_{i}^{h,k})
    \vspace{-0.25cm}
\end{equation}
where $\eta$ is the learning rate and $\widetilde{\nabla} f_i(\widetilde{\boldsymbol{w}}_{i}^{h,k})$ is the gradient of the loss for LoRA layers $\widetilde{\boldsymbol{w}}_{i}^{h,k}$ at local iteration $k \in [1, T]$ in round $h$.
After that, the device $i$ sends the updated LoRA layers $\widetilde{\boldsymbol{w}}_{i}^{h+1}$ to the PS for global aggregation as follows: 
\vspace{-0.15cm}
\begin{equation}
    \label{global-aggregation}
   \widetilde{\boldsymbol{w}}^{h+1} = \frac{1}{N} \sum_{i =1}^{N} \widetilde{\boldsymbol{w}}_i^{h+1}
   \vspace{-0.2cm}
\end{equation}
Finally, the PS broadcasts the aggregated LoRA layers $\widetilde{\boldsymbol{w}}^{h+1}$ to all devices and then proceeds to the next round, iteratively refining the global LoRA layers through repeated local updates and aggregation.

\vspace{-0.15cm}
\subsection{Split Federated Fine-Tuning of LLMs}
To protect the privacy of LLMs and reduce the memory as well as computing burden on resource-constrained devices, split federated fine-tuning (\eg, SplitLoRA \cite{lin2024splitlora}, SplitLLM \cite{zhang2025splitllm}) serves as an alternative solution to fine-tune LLMs on the complex and domain-specific data.
The fundamental concept of SplitLoRA is to split the full LLM $\boldsymbol{w} = \{\overline{\boldsymbol{w}}, \widetilde{\boldsymbol{w}}\}$ into two sub-LLMs at the designated split layer, denoted as $\boldsymbol{w}=[\boldsymbol{w}_b, \boldsymbol{w}_p]$, where $\boldsymbol{w}_b$ and $\boldsymbol{w}_p$ represent the bottom LLM and top LLM, respectively.
The PS holds the top LLM $\boldsymbol{w}_p=\{\overline{\boldsymbol{w}}_p, \widetilde{\boldsymbol{w}}_p\}$, while the device $i$ fine-tunes a bottom LLM $\boldsymbol{w}_{b,i}=\{\overline{\boldsymbol{w}}_b, \widetilde{\boldsymbol{w}}_{b,i}\}$.
By only fine-tuning the bottom LoRA layers $\widetilde{\boldsymbol{w}}_{b,i}$ within the bottom pre-trained LLM $\overline{\boldsymbol{w}}_b$, the computing and memory burden of devices can be significantly reduced, compared to the traditional FedLLM frameworks.

The basic fine-tuning process of SplitLoRA involves three main stages.
Firstly, each device performs forward propagation on the bottom LLM with a batch of data samples, and delivers the features of the split layer to the PS.
Subsequently, the PS conducts forward propagation and backward propagation to update the top LoRA layers.
Then, the PS sends the corresponding gradients back to the devices, enabling them to update their bottom LoRA layers through backward propagation.
In round $h$, the bottom LLM on each device $i$ at iteration $k$ is denoted as $\boldsymbol{w}_{b,i}^{h,k}=\{\overline{\boldsymbol{w}}_b, \widetilde{\boldsymbol{w}}_{b,i}^{h,k}\}$, and one iteration for updating the bottom LoRA layers $\widetilde{\boldsymbol{w}}_{b,i}^{h,k}$ is expressed as:
\vspace{-0.1cm}
\begin{equation}
    \widetilde{\boldsymbol{w}}_{b,i}^{h,k+1}=\widetilde{\boldsymbol{w}}_{b,i}^{h,k}- \eta \cdot \widetilde{\nabla} f_{b,i}(\widetilde{\boldsymbol{w}}_{b,i}^{h,k})
    \vspace{-0.1cm}
\end{equation}
where $\widetilde{\nabla} f_{b,i}(\widetilde{\boldsymbol{w}}_{b,i}^{h,k})$ is the gradient of the loss for bottom LoRA layers $\widetilde{\boldsymbol{w}}_{b,i}^{h,k}$.
In round $h$ let $\boldsymbol{w}_p^{h,k}=\{\overline{\boldsymbol{w}}_p, \widetilde{\boldsymbol{w}}_p^{h,k}\}$ represent the top LLM on the PS at the iteration $k$.
Then, the process of one iteration to update the top LoRA layers $\widetilde{\boldsymbol{w}}_p^{h,k}$ is expressed as:
\vspace{-0.25cm}
\begin{equation} \label{eq:backward}
    \widetilde{\boldsymbol{w}}_p^{h,k+1}=\widetilde{\boldsymbol{w}}_p^{h,k}- \frac{\eta}{N} \sum_{i=1}^{N}\widetilde{\nabla} f_{p,i}(\widetilde{\boldsymbol{w}}_p^{h,k})
\vspace{-0.25cm}
\end{equation}
where $\widetilde{\nabla} f_{p,i}(\widetilde{\boldsymbol{w}}_p^{h,k})$ is the gradient of the loss function with feature from device $i$ for top LoRA layers $\widetilde{\boldsymbol{w}}_{p}^{h,k}$.
Similar to FedLoRA, the PS in SplitLoRA needs to synchronize the bottom LoRA layers from all devices after completing one pass over their local dataset as follows:
\vspace{-0.2cm}
\begin{equation}
    \widetilde{\boldsymbol{w}}_{b}^{h+1} = \frac{1}{N} \sum_{i =1}^{N} \widetilde{\boldsymbol{w}}_{b,i}^{h+1}
    \vspace{-0.2cm}
\end{equation}
After receiving the updated bottom LoRA layers $\widetilde{\boldsymbol{w}}_{b}^{h+1}$ from the PS, all devices move to the next round.

\subsection{Our Proposed Framework}
The existing split federated fine-tuning methods inevitably suffer from a sequential execution bottleneck, resulting in non-negligible fine-tuning latency.
Herein, we introduce \method, a novel split federated fine-tuning framework that allows pipeline parallelism by removing on-device backward propagation in fine-tuning.
To address heterogeneity issues and ensure effective fine-tuning, SplitFT adaptively adjusts the split layer for each device to balance feature generation rates and proposes progressive feature patching, which gradually and selectively patches features from multiple split layers to form a final IID mixed sequence.


\begin{figure}[t]
    \centering
    \includegraphics[width=1\columnwidth]{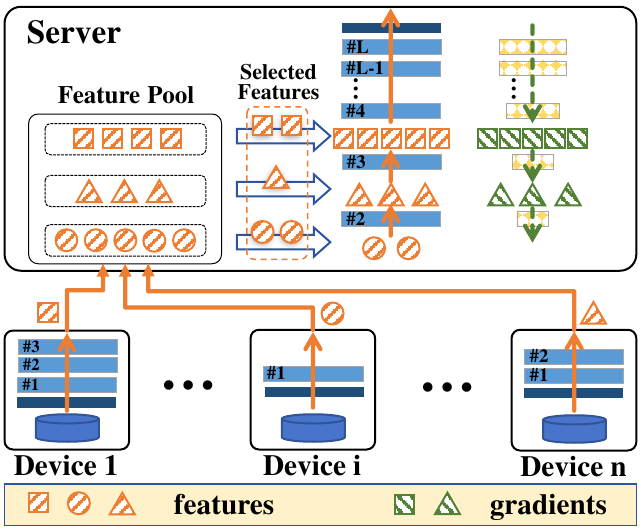}
    \vspace{-0.45cm}
    \caption{Illustration of \method. Without on-device backward propagation, the devices can perform forward propagation and upload features to the feature pool on the PS uninterruptedly, which will select appropriate features from multiple split layers for progressive feature patching.}
    \label{fig:method}
    \vspace{-0.2cm}
\end{figure}

We present the \method framework in Figure \ref{fig:method}.
The device $i$ loads the pre-trained bottom LLM $\overline{\boldsymbol{w}}_{b,i}$ with the split layer $l_i$, while the PS maintains the top LLM $\boldsymbol{w}_p=\{\overline{\boldsymbol{w}}_p, \widetilde{\boldsymbol{w}}_p\}$ and updates the top LoRA layers $\widetilde{\boldsymbol{w}}_p$.
By eliminating on-device backward propagation, device $i$ can perform forward propagation on the bottom LLM $\overline{\boldsymbol{w}}_{b,i}$, and upload the feature $g_i$ to the feature pool on the PS without interruption.
Then, the PS selects features from multiple split layers and progressively patches them layer by layer during forward propagation through the top LLM $\boldsymbol{w}_p$, forming a final IID mixed sequence at the deep split layer $l_d$.
Subsequently, the PS completes forward propagation with the final mixed sequence and obtains the mixed large-size gradient to update LoRA layers $\widetilde{\boldsymbol{w}}_p$ via Eq. \eqref{eq:backward}.
During backward propagation, the PS needs to progressively dispatch the gradients corresponding to the previous layer from the mixed large-size gradient, thereby ensuring the smooth and correct updating of LoRA layers.


\method aims to harness the large number of features received from the device to ensure effective and efficient fine-tuning of the LoRA layers.
On one hand, features arriving at the PS originate from devices with different bottom LLMs, whose split layers range from shallow layer $l_s$ to deep layer $l_d$.
As the features of shallow layers can be transformed into deep features, \method progressively patches them from shallow to deep layers, constructing final IID mixed sequences with various combinations.
However, each feature in the feature pool updates the LoRA layers only once to avoid potential overfitting.
Therefore, \method needs to select features from multiple split layers carefully to ensure subsequent progressive feature patching.
On the other hand, in \method, the LoRA layers between shallow and deep split layers are still updated unevenly with the increasing number of aggregated features, leading to a negative impact on final LLM accuracy.
Therefore, \method expects to constrain the disparity among the split layers to narrow $|l_d-l_s|$, which in turn prevents \method from fully leveraging the computing capacity of powerful devices and limits the potential gains in overall fine-tuning efficiency.
The coupled relationship between adaptive model splitting and progressive feature patching makes it challenging to strike a balance between fine-tuning efficiency and LLM accuracy.

To this end, \method is designed to determine the optimal split layer $l_i$ with a suitable number of local $K_i$ iterations for each device $i$, and develop effective feature selection for progressive feature patching, to improve fine-tuning efficiency and enhance final model accuracy simultaneously.
Besides, since features from device $i$ with the same split layer $l_i$ are duplicated after completing one epoch of local dataset, device $i$ periodically synchronizes new splitting strategy with the latest LoRA layers corresponding to the bottom LLM, thereby fully leveraging local data and computing resources.
Informed by the known trade-off between rank size, convergence speed, and overfitting, \method proportionally increases the rank $r_l$ of each LoRA layer $l$ in the top LoRA layers $\widetilde{\boldsymbol{w}}_p$ to adapt its representation capacity, thereby further enhancing fine-tuning performance.
The details of these co-designed mechanisms are presented in the next Section.



%% file: contents/design.tex
This section will illustrate the detailed design of \method to balance the trade-off between
fine-tuning efficiency and LLM accuracy under the heterogeneity restrictions.
We firstly present the overview of \method in Section \ref{sec:overview}.
Then we give the details of the local component on devices in Section \ref{sec:local_component}.
The process of making the adaptive (model) splitting, feature selection, and LoRA configuration strategies in the control component is presented in Section \ref{sec:control_component}.
Finally, we present the fine-tuning component to update the LoRA layers within the top LLM in Section \ref{sec:fine-tuning_component}.

\vspace{-0.15cm}
\subsection{Overview} \label{sec:overview}
\begin{figure}[!t]
	\centering
	\includegraphics[width=1\columnwidth]{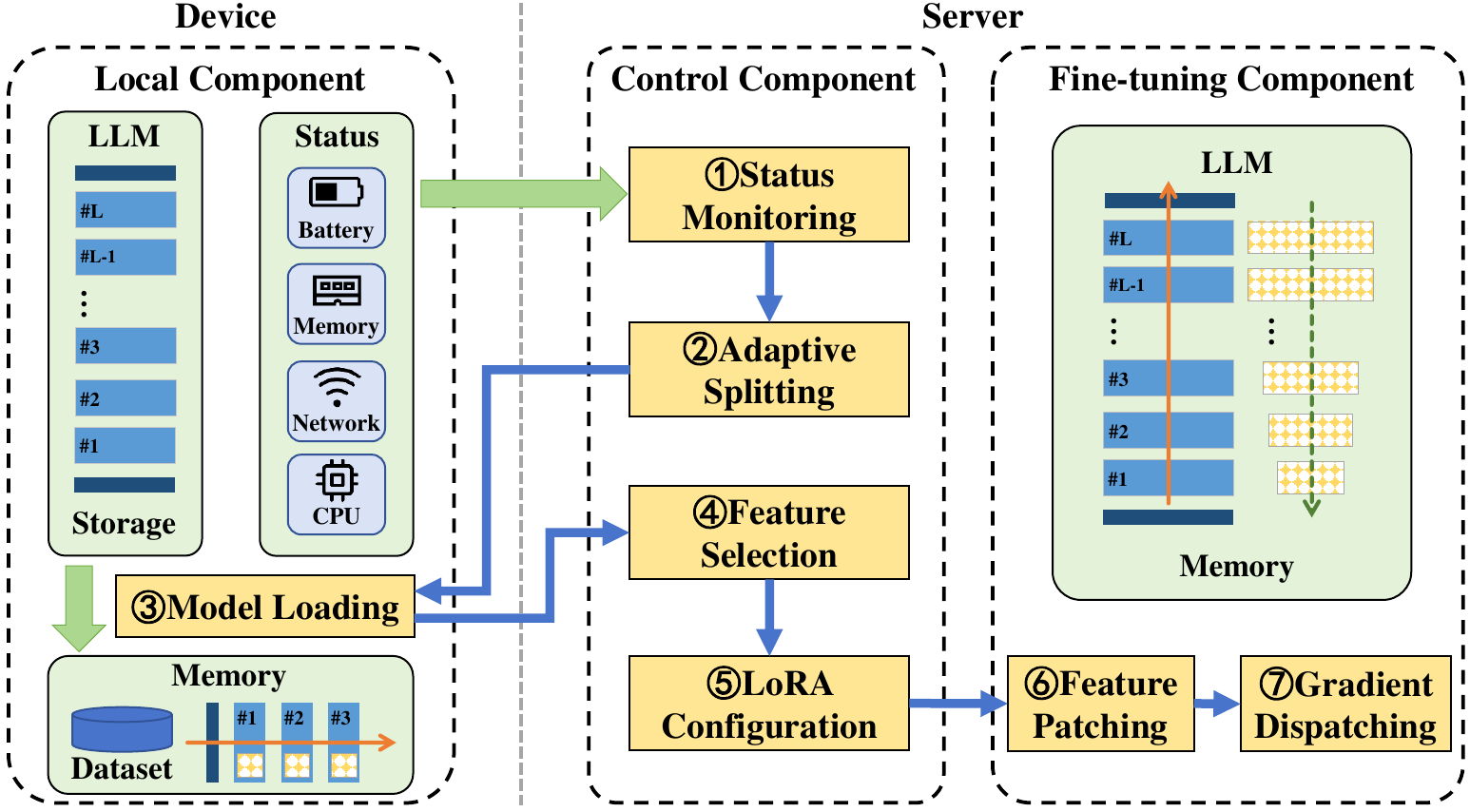}
    \vspace{-0.6cm}
	\caption{Overview of \method}
	\label{fig:overview}
    \vspace{-0.2cm}
\end{figure}

The overall design of \method is illustrated in Figure \ref{fig:overview}.
\method consists of three key components, \ie, local component (including model loading module) at the device side, control component (including status monitoring, adaptive splitting, feature selection, and LoRA configuration modules), and fine-tuning component (including feature patching and gradient dispatching modules) at the PS side.
Before participating in fine-tuning, all devices can download the pre-trained LLM to their storage.
During fine-tuning, the status monitoring module (\circled{1}) periodically collects state information (\eg, battery level, free memory, label distribution) from all devices.
Upon the device's status, the adaptive splitting module (\circled{2}) determines the suitable split layer with the number of local iterations for each device and sends the corresponding LoRA layers to it.
Subsequently, the on-device model loading module (\circled{3}) loads the sub-LLM from the storage into the memory and injects the LoRA layers, building the bottom LLM for the device to perform forward propagation and upload features to the feature pool quickly.
At each iteration on the PS, the feature selection module (\circled{4}) constructs the feature set from the feature pool to form a final approximate IID mixed feature sequence, while the LoRA configuration module (\circled{5}) dynamically configures diverse LoRA rank increments for each LoRA layer within the top LLM.
Upon the feature set and LoRA configurations, the feature patching module (\circled{6}) progressively patches the features layer by layer during forward propagation, while the gradient dispatching module (\circled{7}) progressively dispatches the gradients corresponding to the previous layer from the mixed large-size gradient during backward propagation.


\vspace{-0.15cm}
\subsection{Local Component} \label{sec:local_component}
In \method, after loading the bottom LLM based on the adaptive splitting strategy, the devices mainly perform forward propagation on their local datasets and upload corresponding features to the PS without interruption in each local round.

\textbf{Model Loading.}
The parameters of the pre-trained LLM $\overline{\boldsymbol{w}}$ remain unchanged during the fine-tuning process and are too numerous to be transmitted quickly between the PS and devices.
Therefore, the device $i$ would download the pre-trained LLM $\overline{\boldsymbol{w}}$ to the storage in advance before participating in fine-tuning.
Upon the adaptive splitting strategy from the PS in local round $h_i$, device $i$ loads the sub-LLM $\overline{\boldsymbol{w}}_{b,i}^{h_i}$ from the storage into the memory and injects the latest corresponding LoRA layers $\widetilde{\boldsymbol{w}}_{b,i}^{h_i}$ from the PS to build the bottom LLM $\boldsymbol{w}_{b,i}^{h_i}$.
Given that the size of LoRA layers is significantly smaller than that of the pre-trained LLM (typically under 1\% of its size), the transmission overhead of downloading these LoRA layers is negligible for each device in each local round.

Subsequently, at iteration $k$ in local round $h_i$, the device $i$ performs forward propagation with its bottom LLM on the local dataset $\mathbb{D}_i$ with batch size $d$ and uploads the feature $g_{i}^{h_i,k}$ (\ie, the output of the bottom LLM $\boldsymbol{w}_{b,i}^{h_i}$) as well as the corresponding labels to the feature pool on the PS.
We denote the number of iterations (\ie, the number of feature uploads to the PS) in local round $h_i$ of device $i$ with the bottom LLM $\boldsymbol{w}_{b,i}^{h_i}$ as $K_i^{h_i}$.
Given that the features from device $i$ with the same split layer $l_i$ are duplicated after completing one epoch of the local dataset $\mathbb{D}_i$, the number of iterations $K_i^{h_i}$ in local round $h_i$ of device $i$ cannot exceed $\mathcal{K}_i$, \ie, the number of iterations required to complete one epoch.
Accordingly, \method makes the adaptive splitting strategy with the suitable number of iterations $K_i^{h_i}$ for device $i$ in local round $h_i$ to improve the utilization of computing resources and local data.


\vspace{-0.2cm}
\subsection{Control Component} \label{sec:control_component}
Before the local round $h_i$ of device $i$, the control component of the PS is implemented to estimate the state information of device $i$ by the status monitoring module, and generates the adaptive splitting strategy $l_i^{h_i}$ by the adaptive splitting module.
While at each global iteration $t$ of updating the LoRA layers $\widetilde{\boldsymbol{w}}_p^t$ within the top LLM $\boldsymbol{w}_p^t$, the control component needs to construct the feature set $\mathcal{S}^t$ to form a final IID mixed feature sequence by the feature selection module and adaptively configures suitable LoRA rank $r_l^t$ for each LoRA layer $l$ by the LoRA configuration module.

\textbf{Status Monitoring.}
To make adaptive splitting and feature selection strategies in the control component, it is necessary to monitor current states of all devices (\eg, battery level, available memory, computing and communication capabilities, label distribution).
Firstly, the PS can directly capture the battery level $C_i^{h_i}$ and available memory $\mathcal{M}_i^{h_i}$ of device $i$ in local round $h_i$.
These measurements dictate the maximum size of the bottom LLM that the device can load, and restrict the number of local iterations performed in its local rounds.


Secondly, to devise an effective adaptive splitting strategy, it is essential to gather the time-varying computing and communication capabilities of participating devices.
As proxies for these capacities, we measure the per-iteration computing time $\mu_{i}^{h_i}$ of the bottom LLM $\boldsymbol{w}_{b,i}^{h_i}$ for each device $i$ in local round $h_i$, and the corresponding feature transmission time $\beta_{i}^{h_i}$ of one iteration, respectively.
During fine-tuning, devices locally record these values and forecast future ones via a moving average, enabling proactive adaptation in subsequent rounds.


Thirdly, the feature selection module needs to construct the feature set $\mathcal{S}^t$, whose data distribution is expected to approximate IID, from the feature pool by progressive feature patching to form the final IID mixed feature sequence at global iteration $t$.
Herein, the label distribution, a vector $\textbf{V}=\{v_j \geq 0, j\in [1,M]\}$ ($\sum_{j=1}^{M}v_j=1$) to parameterize a categorical distribution of class labels over $M$ classes, is required to assist in the adaptive splitting module.
In conventional split federated fine-tuning methods \cite{liao2024mergesfl, thapa2022splitfed}, the devices deliver the features with corresponding labels to the PS for updating the LoRA layers, which enables the PS to directly collect the labels of features from all devices and generate the label distribution $\textbf{V}_i$ of device $i$.

\textbf{Adaptive Splitting.}
Due to the limited memory and computing capacity, it is difficult, even impossible, for devices to load the entire LLM into memory to participate in fine-tuning.
Therefore, \method is designed to determine the optimal split layer and number of iterations for each device before starting the new local round, tailoring the computational load of the bottom LLMs to their specific resource capacity and fully utilizing their computing resources.


Firstly, to ensure the user experience for other applications and stable on-device forward propagation, 
the occupied memory by the bottom LLM $\boldsymbol{w}_{b,i}^{h_i}$ for device $i$ in local round $h_i$ (denoted as $m_i^{h_i}$) cannot exceed the available memory $\mathcal{M}^{h_i}_i$ of device $i$, expressed as follows:
\vspace{-0.1cm}
\begin{equation}
    m_i^{h_i} \leq \mathcal{M}^{h_i}_i
    \vspace{-0.1cm}
\end{equation}
Otherwise, the efficiency of on-device forward propagation would be impaired, and the user experience for other applications may be compromised.
Secondly, the units of energy consumption per iteration for device $i$ running the bottom LLM $\boldsymbol{w}_{b,i}^{h_i}$ in local round $h_i$ is denoted as $c_i^{h_i}$.
Given the available battery capacity $C_i^{h_i}$ of device $i$ for uploading all features to the PS in the local round $h_i$, the total number of iterations $K_i^{h_i}$ is constrained as follows:
\vspace{-0.1cm}
\begin{equation}
    K_i^{h_i} \cdot c_i^{h_i} \leq C_i^{h_i}
    \vspace{-0.1cm}
\end{equation}
Thirdly, during each local round $h_i$, device $i$ performs forward propagation uninterruptedly and uploads the feature $g_i^{h_i,k}$ at iteration $k$ immediately.
Given limited bandwidth, the feature transmission time becomes considerable.
Moreover, simultaneously transmitting a large volume of features to the PS would cause bandwidth contention, leading to prolonged transmission delays and reduced fine-tuning efficiency.
To prevent such contention and ensure timely feature uploading, the computing time per iteration $\mu_{i}^{h_i}$ of device $i$ in local round $h_i$ must be no less than the corresponding feature transmission time $\beta_{i}^{h_i}$.
This constraint is formalized as:
\vspace{-0.1cm}
\begin{equation}
    \mu_{i}^{h_i} \ge \beta_{i}^{h_i}
    \vspace{-0.1cm}
\end{equation}
Taking all the above factors into consideration, the adaptive splitting module on the PS would determine the optimal split layer $l_i^{h_i}$ and a suitable number of iterations $K_i^{h_i}$ for device $i$ in local round $h_i$.

\textbf{Feature Selection.}
During fine-tuning, all devices perform forward propagation and upload features to the feature pool on the PS in rapid succession by eliminating on-device backward propagation.
To handle statistical heterogeneity and speed up the fine-tuning process, the feature selection module constructs the feature set $\mathcal{S}^t$ from the feature pool to form the final IID mixed feature sequence at global iteration $t$ for updating the LoRA layers $\widetilde{\boldsymbol{w}}_p$ within the top LLM $\boldsymbol{w}_p$.

We firstly define the IID distribution as $\Phi_0$.
If the data of all devices follows an IID distribution, we can get $\Phi_0=\frac{1}{N}\sum_{i=1}^N \textbf{V}_i$, where $\textbf{V}_i$ is the label distribution of device $i$.
Besides, the label distribution of feature from device $i$ is denoted as $\textbf{v}_i$.
Considering the feature set $\mathcal{S}^t=\{g_{i}^t,...,g_{j}^t\}, |j-i|=R^t$ with size of $R^t=|\mathcal{S}^t|$ at global iteration $t$, the distribution of feature set $\mathcal{S}^t$ is denoted as:
\vspace{-0.15cm}
\begin{equation}
    \Phi_t = \frac{1}{R^t}\sum_{i=1}^{R^t}\textbf{v}_i, g_i^t \in \mathcal{S}^t
    \vspace{-0.15cm}
\end{equation}
The feature set $\mathcal{S}^t$ for progressive feature patching is expected to meet the requirement that its label distribution $\Phi_t$ is approximately consistent with the IID distribution $\Phi_0$ in \method.
We introduce the KL-divergence $KL(\Phi_t || \Phi_0)$ to measure the gap between $\Phi_t$ and $\Phi_0$ as follows \cite{hershey2007approximating, goldberger2003efficient}:
\vspace{-0.15cm}
\begin{equation}\label{eq:KL}
    KL(\Phi_t || \Phi_0) = \sum_{j=1}^{M} \Phi_t(v_j) \text{log} \frac{\Phi_t(v_j)}{\Phi_0(v_j)}
    \vspace{-0.15cm}
\end{equation}
To improve the fine-tuning performance under non-IID data, it is necessary to control the KL-divergence $KL(\Phi_t || \Phi_0)$ as small as possible.
Besides, to fully utilize the features in the feature pool and speed up fine-tuning, the PS should select enough features (\ie, as large $R^t$ as possible) to update corresponding LoRA layers within the top LLM at global iteration $t$.
Furthermore, to mitigate the updating imbalance of the LoRA layers between shallow split layer $l_s$ to deep split layer $l_d$, the disparity among the split layers $|l_d^t-l_s^t|$ in the feature set $\mathcal{S}^t$ at global iteration $t$ is also expected to be constrained, which in turn limits overall fine-tuning efficiency.
Upon the above factors, the PS can make an effective feature selection strategy to select appropriate features from the feature pool at each global iteration.

In fact, features arriving at the feature pool from device $i$ with the same split layer $l_i^{h_i}$ are duplicated after completing one epoch of the local dataset in local round $h_i$.
Besides, not all of these features can be assigned to the appropriate feature set in time to update the LoRA layers. 
Therefore, device $i$ would periodically synchronize the new splitting strategy with the number of iterations for the next local round.
Besides, the splitting strategy would directly affect the performance of feature selection.
Therefore, upon the requirement of feature selection and the device's working status, we develop the greedy algorithm to search for the optimal split layer $l_i^{h_i}$ and determine the suitable number of iterations $K_i^{h_i}$ for device $i$ before local round $h_i$.

\textbf{LoRA Configuration.}
Although the adaptive splitting and feature selection modules limit the disparity among the split layers,
the LoRA layers $\widetilde{\boldsymbol{w}}_p^t$ are inevitably updated in an unbalanced manner with the increasing number of aggregated features at global iteration $t$.
Besides, large ranks for LoRA layers accelerate fine-tuning but may lead to overfitting, while small LoRA ranks improve performance at the cost of slower convergence.
Informed by the known trade-off between rank size, convergence speed, and overfitting, \method implements a dynamic rank allocation scheme that proportionally increases the rank $r_l^t$ for each LoRA layer $l$ in $\widetilde{\boldsymbol{w}}_p^t$ at global iteration $t$ to adapt their capacity.


For the global LoRA-enhanced LLM $\boldsymbol{w} = \{\overline{\boldsymbol{w}}, \widetilde{\boldsymbol{w}}\}$ with $L+2$ layers (including the input and output layers), there are $L$ LoRA layers injected into the corresponding transformer layers of the pre-trained LLM for fine-tuning.
In \method, we exclusively inject LoRA layers $\widetilde{\boldsymbol{w}}_p$ into the top LLM $\boldsymbol{w}_p$ for fine-tuning to eliminate device idleness and significantly reduce fine-tuning latency.
Firstly, we denote the LoRA rank before fine-tuning of the LoRA layer $l$ as $r^0_l$.
Considering that the LoRA layers close to the output layer need to focus on higher semantic levels and more contextual information, we formulate the initial LoRA rank of LoRA layer $l$ as follows:
\vspace{-0.1cm}
\begin{equation}
    r_l^0 = a \cdot r_{l-1}^0 + b, \quad \forall l = 2, \ldots, L
    \vspace{-0.1cm}
\end{equation}
where $a \geq 1$ and $b \geq 0$ are hyperparameters controlling the initial LoRA rank distribution of LoRA layers $\widetilde{\boldsymbol{w}}_p$, and $r_1^0$ is initialized as a base rank for the first LoRA layer.

Secondly, considering the feature set $\mathcal{S}^t=\{g_{i}^t,...,g_{j}^t\}$ with size of $R^t=|\mathcal{S}^t|$ at global iteration $t$, the total number of features from the $l$-th layer is denoted as $R^t_l$ ($\sum_{l=0}^{L-1} R^t_l = R^t$).
For each LoRA layer $l$ at global iteration $t$ during fine-tuning, we formulate the LoRA rank increment with $r_0^l$ as follows:
\vspace{-0.25cm}
\begin{equation}
    r_l^t = r_{l}^{t-1} + e \cdot \sum_{j=0}^{l-1} R^t_j, \quad \forall l = 1, \ldots, L
    \vspace{-0.2cm}
\end{equation}
where $e \geq 0$ is the hyperparameter controlling the increment rate of the LoRA rank.
The recursive formulation ensures that layers closer to the output are assigned progressively larger ranks, enhancing the representation capacity of LoRA layers in the top LLM, thereby improving fine-tuning performance.

\vspace{-0.2cm}
\subsection{Fine-Tuning Component} \label{sec:fine-tuning_component}
Upon the results of feature selection and LoRA configuration, the PS updates the LoRA layers $\widetilde{\boldsymbol{w}}_p^t$ within the top LLM $\boldsymbol{w}_p^t$ by performing forward propagation with progressive feature patching and backward propagation with gradient dispatching at global iteration $t$.

\textbf{Feature Patching.}
Upon the feature set $\mathcal{S}^t$ at global iteration $t$, the feature patching module firstly performs progressive feature patching during forward propagation through the top LLM $\boldsymbol{w}_p^t$ to obtain the final mixed feature sequence $G^t=[g_{i}^t,...,g_{j}^t], |j-i|=R^t$, which needs to be approximately equivalent to the features derived from IID data samples, enabling the top LoRA layers $\widetilde{\boldsymbol{w}}_p^t$ within the top LLM $\boldsymbol{w}_p^t$ to be updated along a reasonably optimal direction.
Then the PS completes forward/backward propagation with the mixed feature sequence $G^t$ to update corresponding LoRA layers $\widetilde{\boldsymbol{w}}_p^t$ with the learning rate $\eta^t$ at global iteration $t$ as follows:
\vspace{-0.05cm}
\begin{equation}\label{eq:LoRA_fine-tuning}
    \widetilde{\boldsymbol{w}}_{p}^{t+1} = \widetilde{\boldsymbol{w}}_{p}^{t} - \eta^t \cdot \widetilde{\nabla} f_{p}(\widetilde{\boldsymbol{w}}_p^{t})
    \vspace{-0.05cm}
\end{equation}
where $\widetilde{\nabla} f_{p}(\widetilde{\boldsymbol{w}}_p^{t})=\widetilde{\nabla} \ell(G^t; \widetilde{\boldsymbol{w}}_p^{t})/(R^t \cdot d)$ and $d$ is the fixed batch size of each device.

\textbf{Gradient Dispatching.}
After performing forward propagation of LoRA layers $\widetilde{\boldsymbol{w}}_p^t$ within the top LLM $\boldsymbol{w}_p^t$, the PS obtains the mixed large-size gradients $\widehat{G}^{t}$ at global iteration $t$.
To update the different LoRA layers correctly, it is necessary to obtain the gradients corresponding to their features during the progressive feature patching phase.
Concretely, the gradient dispatching module dispatches the gradients corresponding to the previous layer from the mixed large-size gradients $\widehat{G}^t$ into multiple small-size gradients $[\hat{g}_{i}^t,...,\hat{g}_{j}^t]$ to ensure the smooth and correct backward propagation in Eq. \eqref{eq:LoRA_fine-tuning} at global iteration $t$.

%% file: contents/experiment.tex
\subsection{Experimental Settings}
\textbf{System Deployment.}
We conduct extensive experiments to evaluate the performance of \method on an edge computing hardware prototype system.
Specifically, we employ a deep learning GPU workstation as the PS, which is equipped with an Intel(R) Core(TM) i9-10900X CPU, four NVIDIA GeForce RTX 2080Ti GPUs, and 256 GB RAM.
In addition, we employ 80 NVIDIA Jetson kits-including 30 Jetson TX2 units, 40 Jetson Xavier NX units, and 10 Jetson AGX Xavier units\footnote{\url{https://docs.nvidia.com/jetson/}}-to construct a heterogeneous testbed.
The detailed hardware specifications of the three Jetson models are summarized in Table \ref{table:jetson}. 
The Jetson TX2 integrates a 256-core Pascal GPU capable of up to 6 TOPS, along with a dual-core Denver2 and a quad-core ARM Cortex-A57 CPU cluster. 
The NX includes a 384-core NVIDIA Volta GPU (21 TOPS) and a 6-core NVIDIA Carmel ARMv8.2 CPU, providing substantially higher compute capability than the TX2. 
The AGX further increases the available processing resources with a 512-core Volta GPU (32 TOPS) and an 8-core Carmel ARMv8.2 CPU.
Overall, these Jetson platforms span a wide range of compute capabilities, making them suitable for evaluating system behavior under heterogeneous device conditions.

\begin{table}[!t]
\caption{Device technical specifications.}
\vspace{-0.2cm}
\label{table:jetson}
\centering
\begin{tabular}{lcc}
\hline
    & \textbf{AI Performance} & \textbf{GPU Type}  \\ 
\hline
Jetson TX2 & 6 TOPs & 256-core Pascal \\ 
Jetson NX  & 21 TOPs & 384-core Volta\\ 
Jetson AGX  & 32 TOPs & 512-core Volta\\ \hline \hline
& \textbf{CPU Type} & \textbf{ROM} \\  \hline
Jetson TX2 & Denver 2 and ARM 4 & 8 GB LPDDR4\\ 
Jetson NX & 6-core Carmel ARM 8 & 8 GB LPDDR4x\\ 
Jetson AGX  & 8-core Carmel ARM 8 & 32 GB LPDDR4x \\  
\hline
\end{tabular}
\end{table}

In the experiments, we build the software platform based on Docker Swarm \cite{merkel2014docker,naik2016building} and the PyTorch deep learning library \cite{paszke2019pytorch}.
Docker Swarm is used to manage the distributed environment and to monitor the operational status of each device.
PyTorch is employed to implement on-device LLM fine-tuning.
In addition, MPI (Message Passing Interface) is integrated to streamline communication across devices.
The containerized environment enables consistent deployment across heterogeneous devices while facilitating flexible device configuration during experiments.

\textbf{Introducing System Heterogeneity.}
We introduce both computational and communication heterogeneity to reflect realistic variability across on-device environments:

\textbf{1) Computation.}
Jetson TX2, Xavier NX, and AGX devices expose multiple performance modes that adjust CPU availability and CPU/GPU frequency scaling. TX2 supports four modes, whereas NX and AGX each provide eight modes, collectively spanning a broad range of compute capacities. For instance, the AGX with the highest performance mode (\ie, mode 0) achieves fine-tuning 100$\times$ faster than the TX2 with the lowest performance mode (\ie, mode 1). To capture time-varying resource conditions, devices independently resample their operating mode every five rounds.

\textbf{2) Communication.}
All devices connect to the parameter server via WiFi. The 80 devices are divided into four groups positioned 2m, 8m, 14m, and 20m away from the routers. Wireless contention and channel dynamics naturally induce link variability; empirical measurements using iperf3 \cite{tirumala1999iperf} show fluctuating throughput between 1 Mb/s and 30 Mb/s during fine-tuning.




\textbf{Tasks and LLMs.} 
To emulate real-world scenarios, we conduct extensive experiments to evaluate the performance of \method on four representative tasks (\ie, sentiment analysis \cite{medhat2014sentiment}, question answering \cite{rajpurkar2016squad}, semantic equivalence \cite{chandrasekaran2021evolution}, and textual entailment \cite{ghuge2014survey}) in mobile applications. 
Following the previous works \cite{lin2021fednlp, zhang2023fedpetuning, babakniya2023slora, xu2024fwdllm}, we employ two well-suited LLMs (\ie, RoBERTa \cite{liu2019roberta} and DeBERTaV3-large \cite{he2021debertav3}) for these tasks.

1) \textbf{\textit{Sentiment Analysis}} aims to extract subjective (\eg, positive, negative, or neutral) information from text data \cite{medhat2014sentiment}.
For this task, we fine-tune the RoBERTa LLM \cite{liu2019roberta} with 125M parameters on the Stanford Sentiment Treebank (SST-2) dataset \cite{wang2018glue}, which consists of 70,042 sentence samples (including 67,349 fine-tuning samples and 1,821 test samples) from movie reviews with human sentiment annotations. 
RoBERTa is composed of 12 transformer layers, a 768 $\times$ 2 fully connected hidden layer, and a softmax output layer.

2) \textbf{\textit{Question Answering}} focuses on generating concise and accurate answers to questions of natural language, by comprehending the query and retrieving relevant information from data sources \cite{rajpurkar2016squad}.
The Question-answering Natural Language Inference (QNLI) dataset \cite{wang2018glue}, consisting of question-sentence pairs in the corresponding context, is utilized for this task. 
The QNLI dataset includes 104,743 fine-tuning and 5,463 test samples, respectively.
The LLM employed on QNLI is the same as that on SST-2 (\ie, RoBERTa).

3) \textbf{\textit{Semantic Equivalence}} determines whether two given texts convey the same meaning or not, regardless of differences in vocabulary choice or grammar \cite{chandrasekaran2021evolution}. 
We fine-tune DeBERTaV3-large (hereinafter referred to as DeBERTaV3) with 430M parameters on the Quora Question Pairs (QQP) dataset \cite{wang2018glue} for semantic equivalence task.
The QQP dataset is a collection from the website Quora, including 363,846 and 40,430 samples of question pairs for fine-tuning and test, respectively.
DeBERTaV3 consists of 24 transformer layers, a 768 $\times$ 2 fully connected layer, and a softmax output layer.

4) \textbf{\textit{Textual Entailment}} reasons the logical relationship between a given premise and a corresponding hypothesis, which can be classified as entailment, contradiction, or neutral \cite{ghuge2014survey}.
The Multi-Genre Natural Language Inference (MNLI) dataset \cite{wang2018glue}, a crowdsourced collection of sentence pairs with textual entailment annotations, is adopted for textual entailment.
The MNLI dataset consists of 392,702 and 9,815 samples for fine-tuning and test, respectively.
We fine-tune DeBERTaV3 on MNLI in this application.

\begin{figure*}[t]
\centering
\subfigure[SST-2]
{
    \includegraphics[width=0.22\linewidth,height=3.3cm]{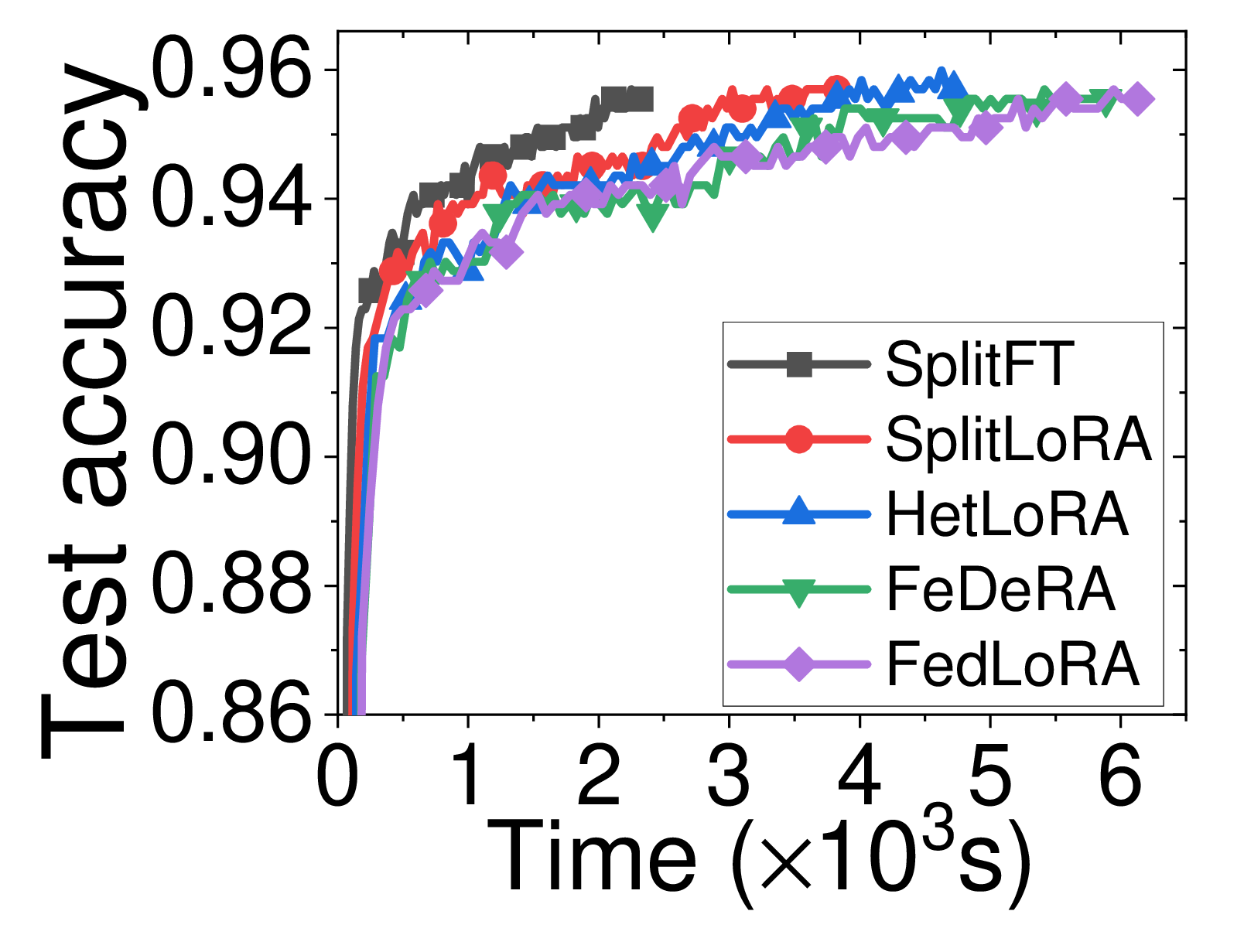}
    \label{fig:01SST_time_acc_iid}
}\quad 
\subfigure[QNLI]
{
    \includegraphics[width=0.22\linewidth,height=3.3cm]{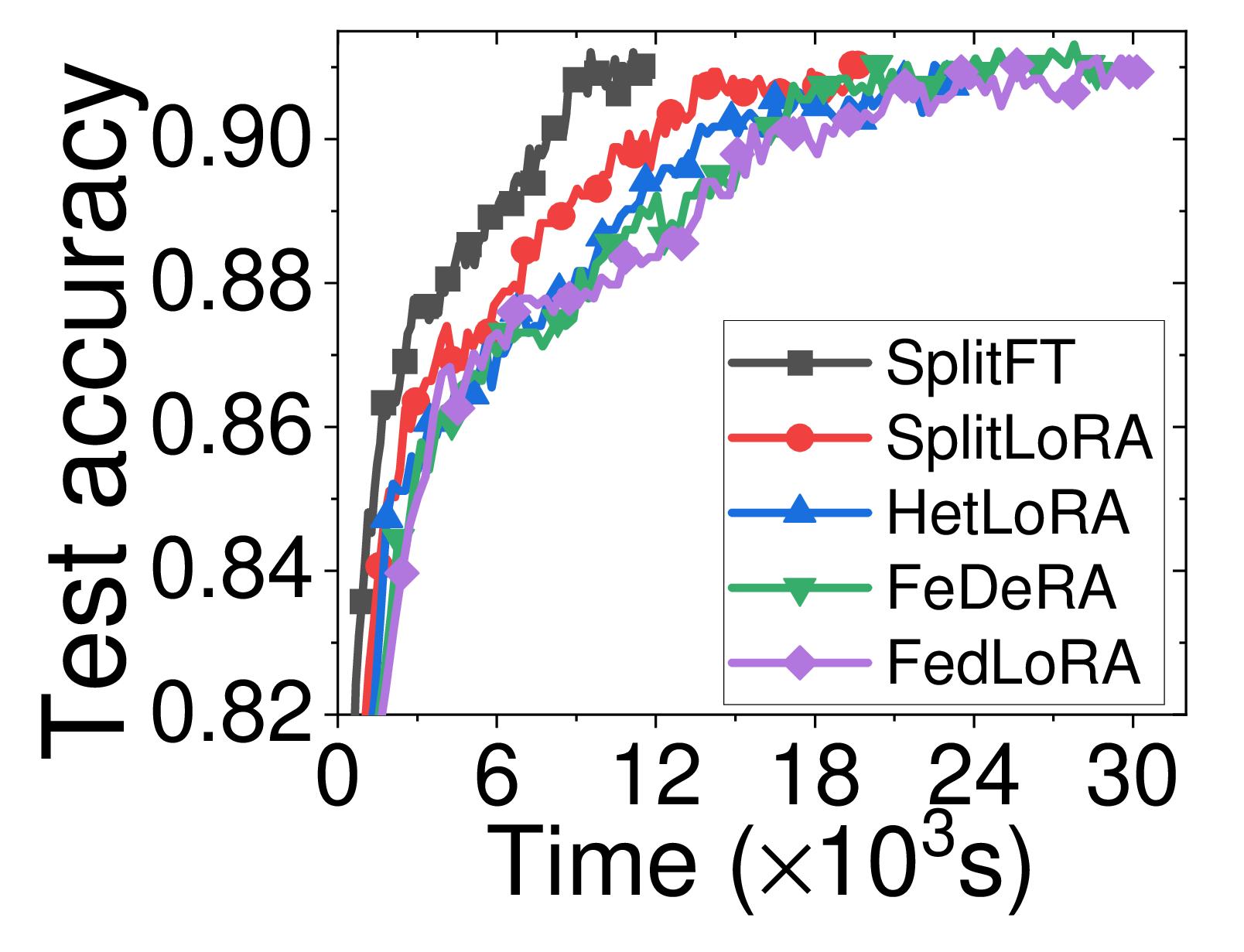}
    \label{fig:02QNLI_time_acc_iid}
}\quad 
\subfigure[QQP]
{
    \includegraphics[width=0.22\linewidth,height=3.3cm]{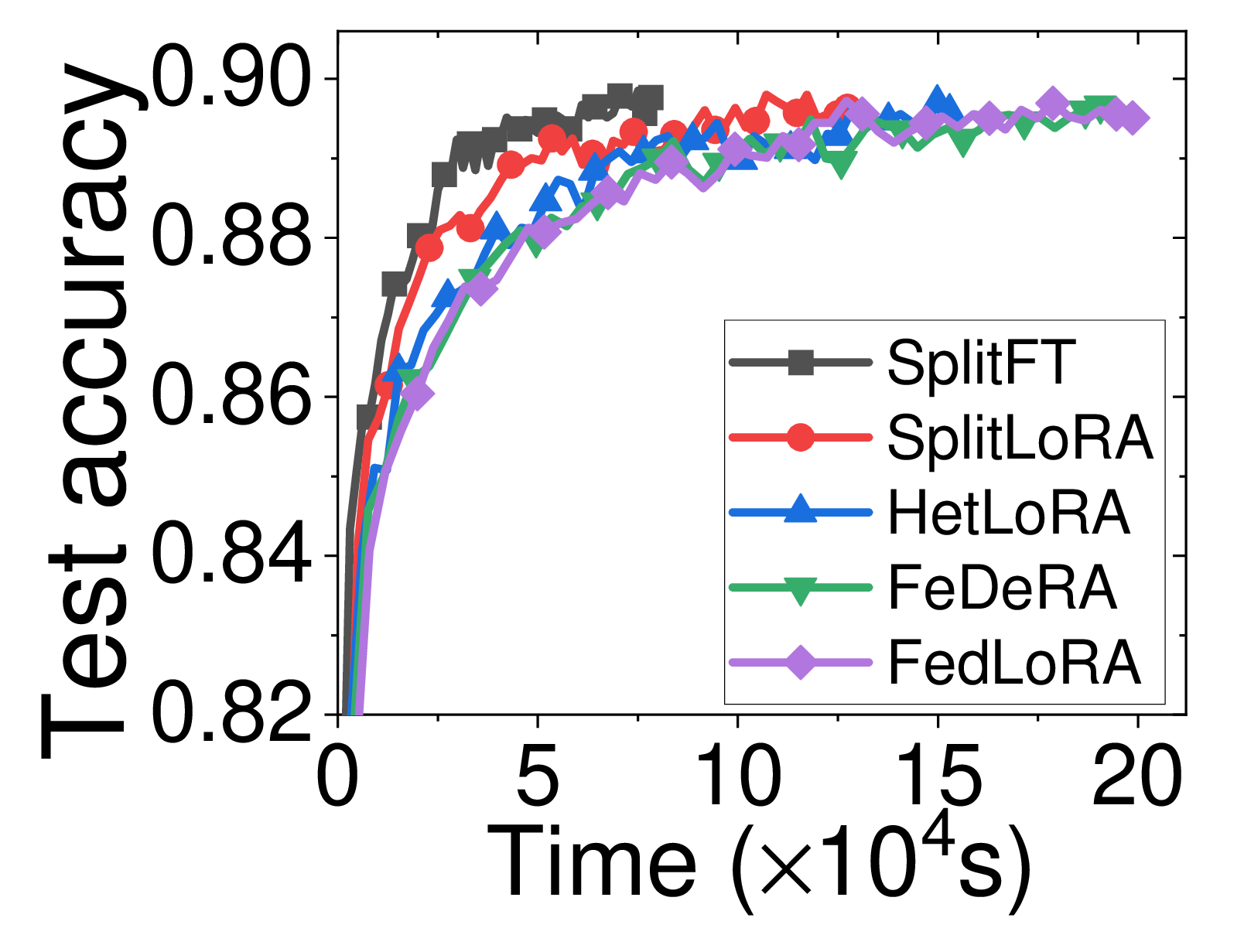}
    \label{fig:03QQP_time_acc_iid}
}\quad
\subfigure[MNLI]
{
    \includegraphics[width=0.22\linewidth,height=3.3cm]{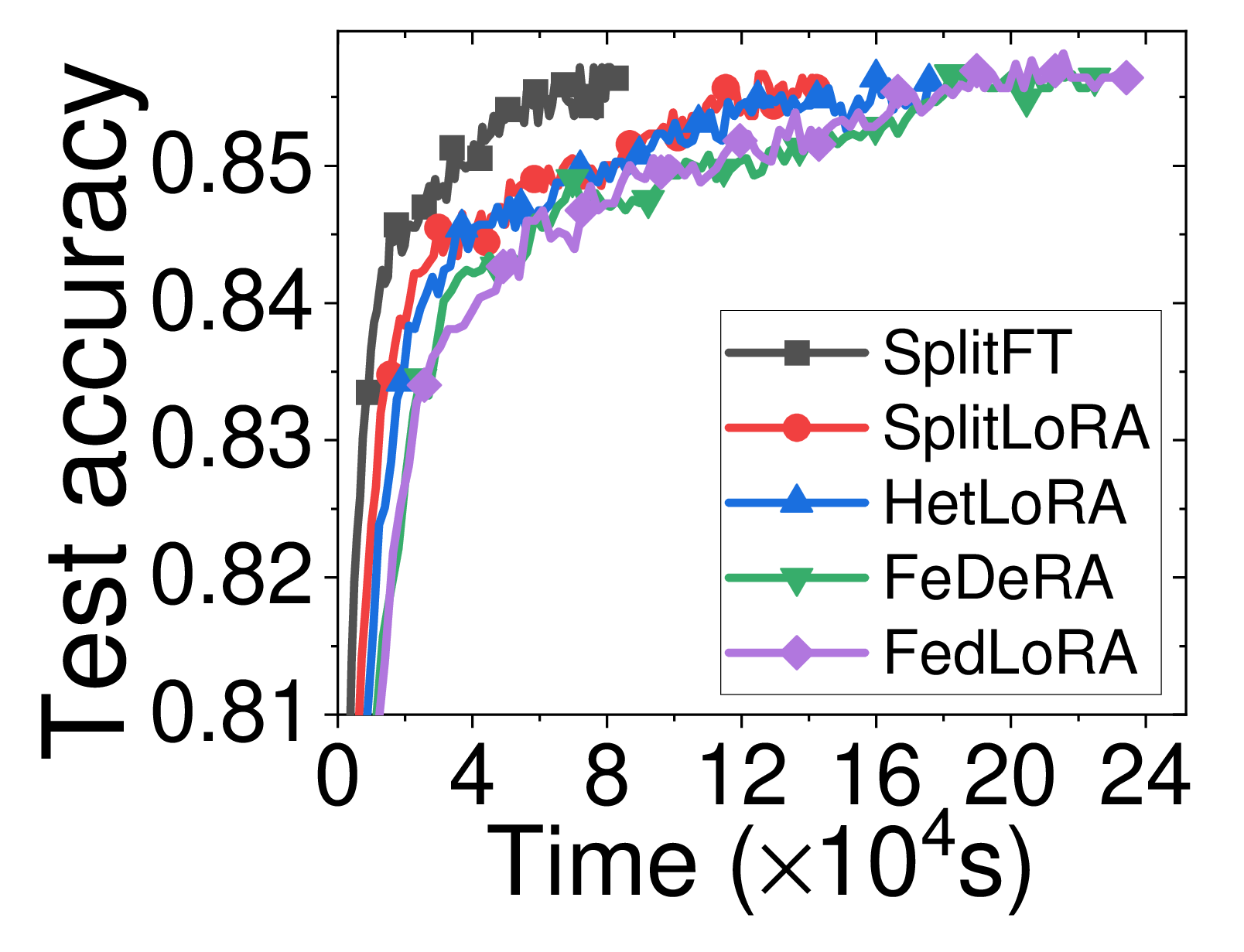}
    \label{fig:04MNLI_time_acc_iid}
}
\caption{Test accuracy of five approaches on the four IID datasets.}
\vspace{-0.2cm}
\label{fig:time_acc_iid}
\end{figure*}

\textbf{Settings of Statistical Heterogeneity.}
In the experiments, fine-tuning samples of each device are drawn independently by a vector $\textbf{v}$.
To create non-IID datasets, we draw from a Dirichlet distribution \cite{lin2021fednlp}, \ie, $\textbf{v}\sim\textit{Dir}(\delta \textbf{q})$, where $\textbf{q}$ characterizes a prior class distribution, and $\delta>0$ is a concentration parameter controlling the identicalness among devices.
With $\delta \rightarrow \infty$, all devices have identical distributions to the prior class distribution (\ie, IID); with $\delta \rightarrow 0$, each device holds data samples from one class, which indicates a high degree of statistical heterogeneity.
We specify 6 values (\eg, $\infty$, 1, 0.5, 0.25, 0.2, 0.1) for $\delta$ to generate different data distributions that cover a spectrum of identicalness, and define $p=1/{\delta}$ (\ie, $p=0,1,2,4,5,10$) to quantify the non-IID levels.
The degree of statistical heterogeneity increases as $p$ increases, and $p$ = 0 is a special case of IIDness.

\textbf{Baselines.}
We adopt four approaches as baselines to evaluate the effectiveness of \method.

1) \textbf{FedLoRA} \cite{zhang2022federated} integrates vanilla LoRA \cite{hu2021lora} into FedLLM, where all the devices fine-tune the same local LLMs with identical LoRA layers initialized by random sampling.

2) \textbf{FeDeRA} \cite{yan2024federa} improves FedLoRA by initializing low-rank matrices with the results of performing singular value decomposition (SVD) on the pre-trained weight matrices to deal with statistical heterogeneity.

3) \textbf{HetLoRA} \cite{cho2023heterogeneous} is an advanced LoRA-based approach for FedLLM, which assigns each device with a diverse but appropriate LoRA rank to enhance the fine-tuning efficiency.

4) \textbf{SplitLoRA} \cite{lin2024splitlora} integrates split federated learning into fine-tuning to alleviate computational as well as memory burdens on resource-constrained devices.

\textbf{Metrics.}
The following metrics are adopted to evaluate the performance of \method and the baselines.

1) \textbf{\textit{Test Accuracy}} reflects the accuracy of the LLMs fine-tuned by different approaches on the test datasets, measured by the proportion of correctly predicted data.
Specifically, we record the test accuracy of the global LLM with the aggregated and updated LoRA layers at the PS in each aggregation round for the baselines.
For fair comparison, the accuracy in \method would be recorded periodically, when the update level of the LoRA layer in \method is the same as that of one round of aggregation in the baseline.

2) \textit{\textbf{Time-to-Accuracy}} represents the total wall-clock time required for fine-tuning an LLM to achieve a target accuracy (\ie, fine-tuning time). 
For fair comparisons, we set the target accuracy as the minimum accuracy achieved by the four approaches. 
We record the completion time of each aggregation round (\ie, synchronized with the accuracy recording), summing it up to obtain the total fine-tuning time, and also record the average idle time of devices to reflect the fine-tuning efficiency of different approaches.

\begin{figure*}[t]
\centering
\subfigure[SST-2]
{
    \includegraphics[width=0.22\linewidth,height=3.3cm]{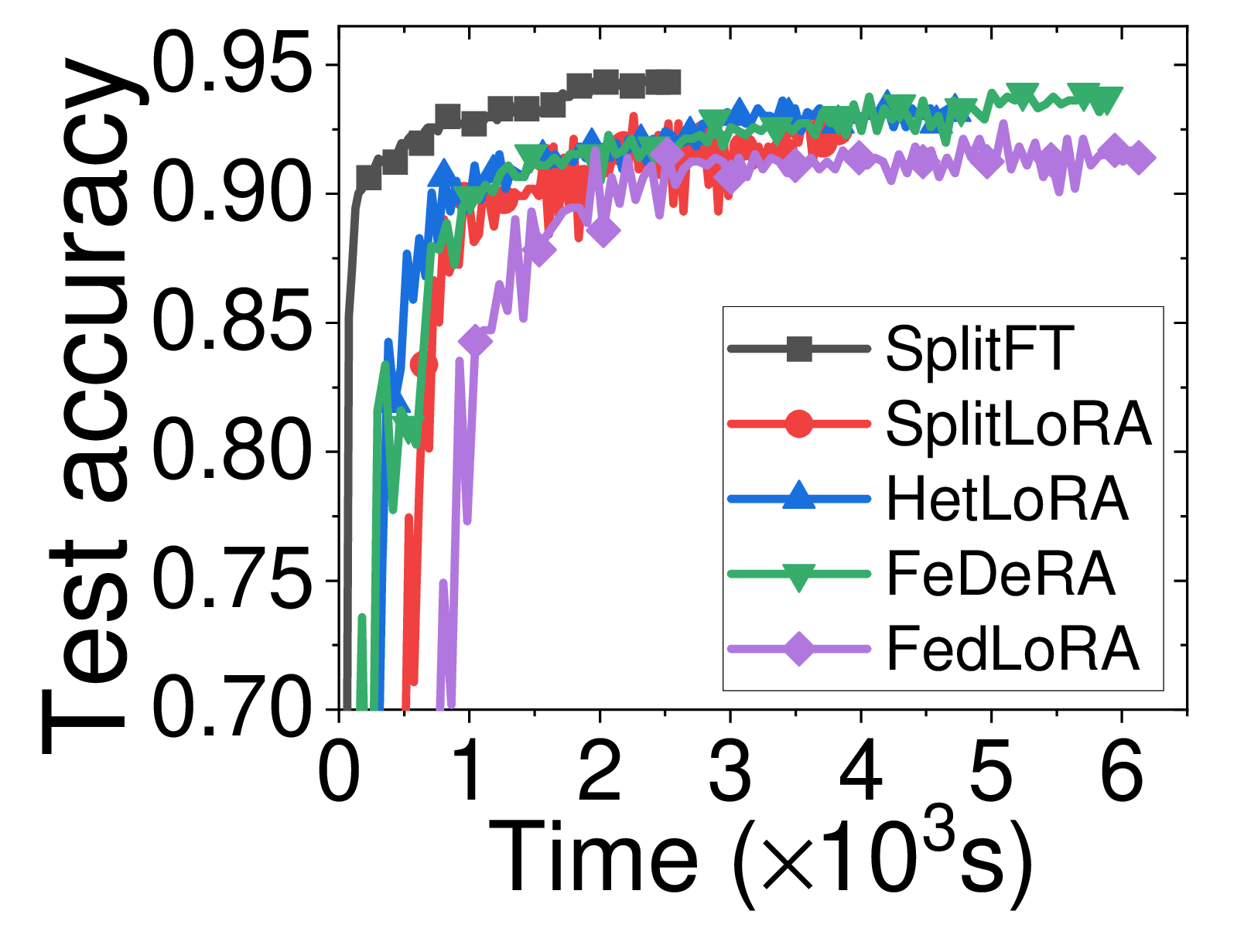}
    \label{fig:01SST_time_acc_noniid}
}\quad 
\subfigure[QNLI]
{
    \includegraphics[width=0.22\linewidth,height=3.3cm]{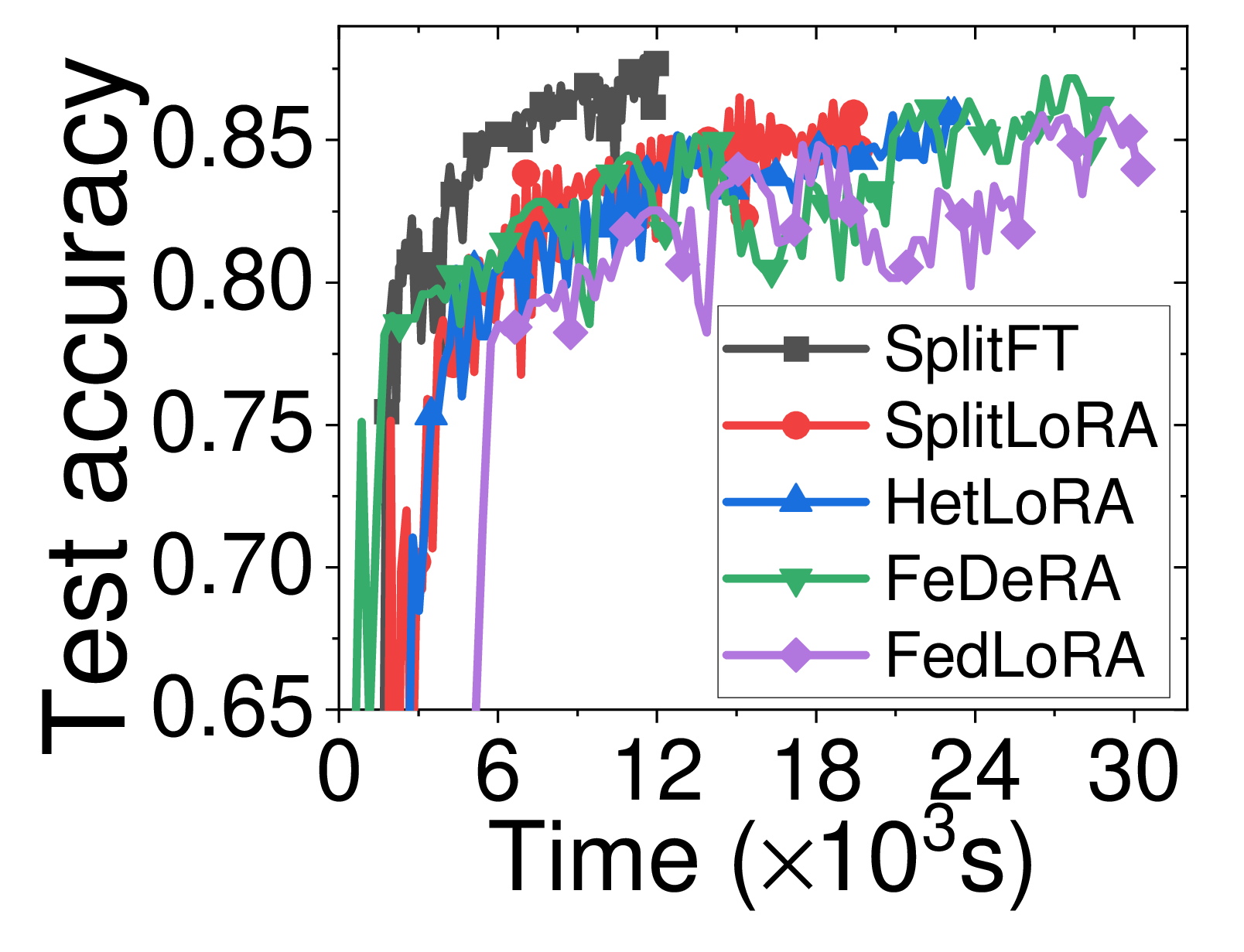}
    \label{fig:02QNLI_time_acc_noniid}
}\quad 
\subfigure[QQP]
{
    \includegraphics[width=0.22\linewidth,height=3.3cm]{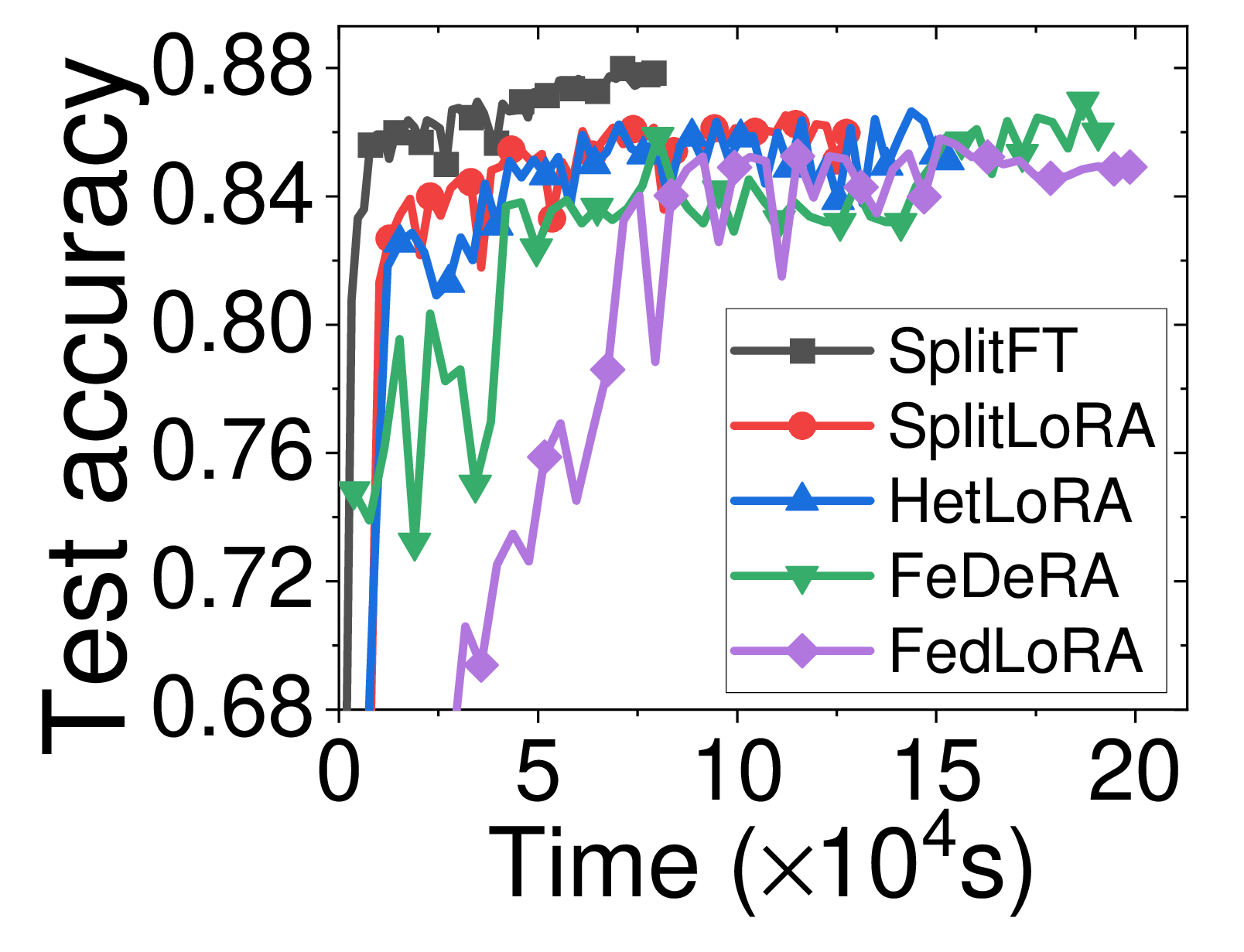}
    \label{fig:03QQP_time_acc_noniid}
}\quad
\subfigure[MNLI]
{
    \includegraphics[width=0.22\linewidth,height=3.3cm]{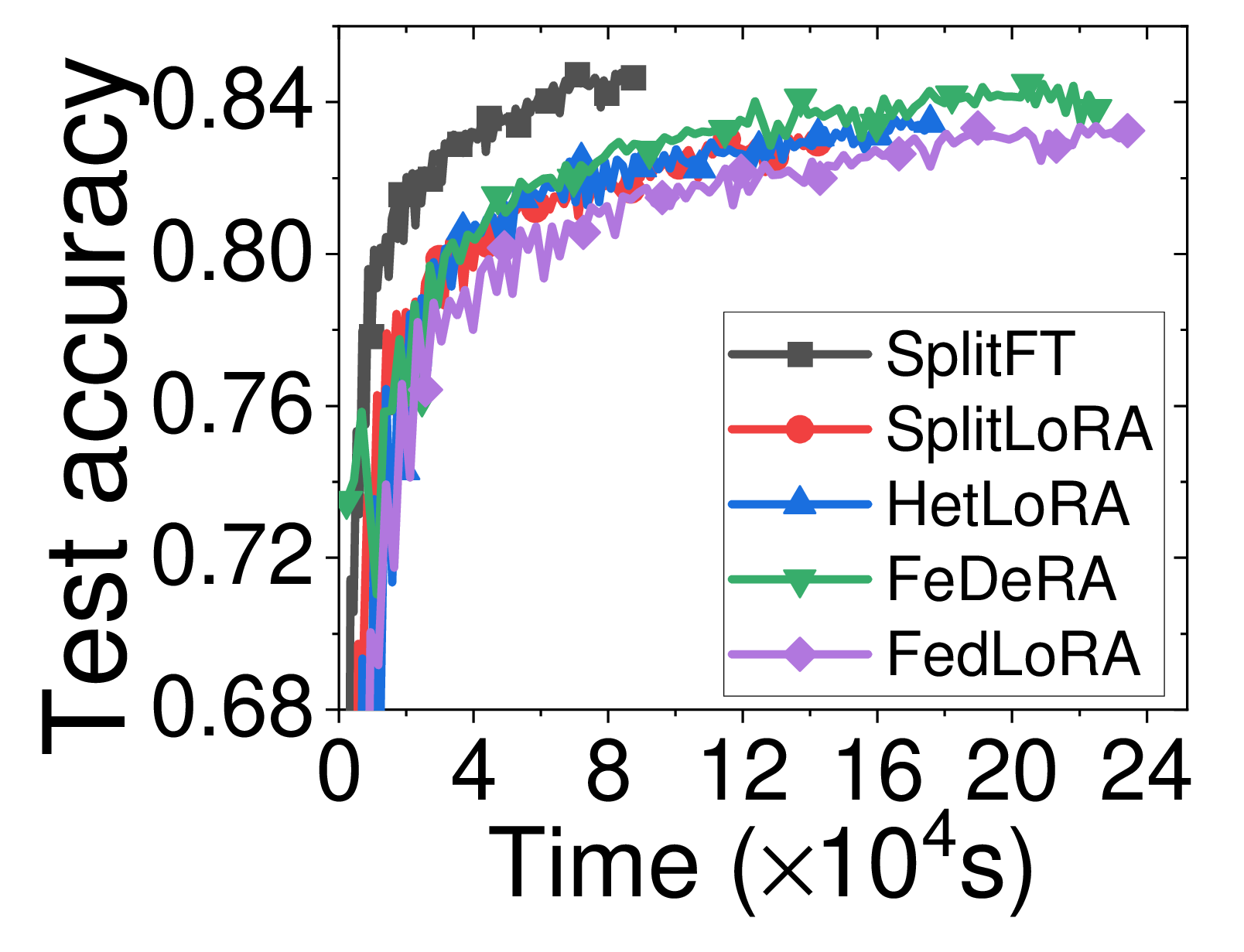}
    \label{fig:04MNLI_time_acc_noniid}
}
\vspace{-0.3cm}
\caption{Test accuracy of five approaches on the four non-IID datasets.}
\label{fig:time_acc_noniid}
\vspace{-0.1cm}
\end{figure*}

\begin{figure*}[!t]
\centering
\subfigure[SST-2]
{
    \includegraphics[width=0.22\linewidth,height=3.3cm]{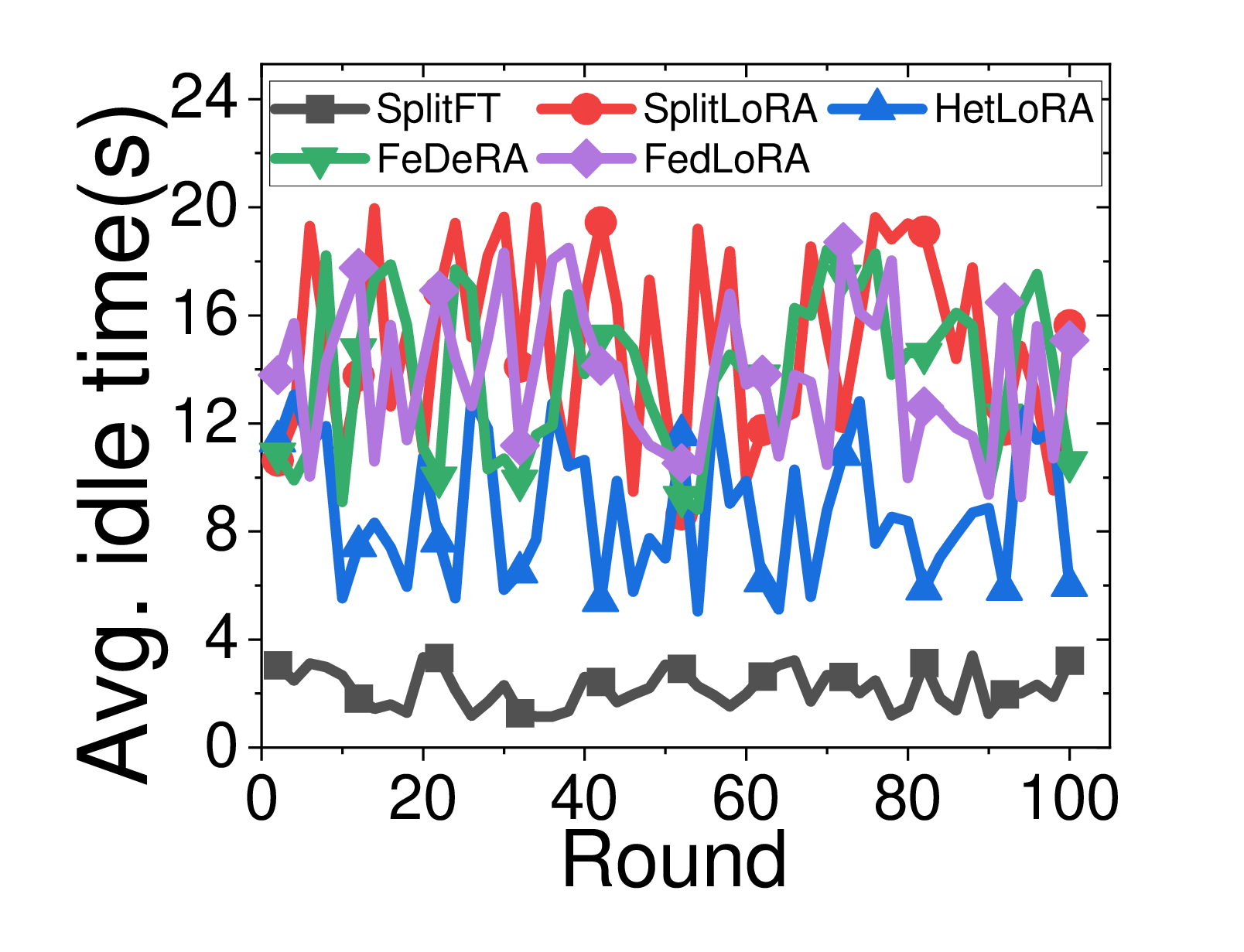}
    \label{fig:01SST_waiting_time}
}\quad 
\subfigure[QNLI]
{
    \includegraphics[width=0.22\linewidth,height=3.3cm]{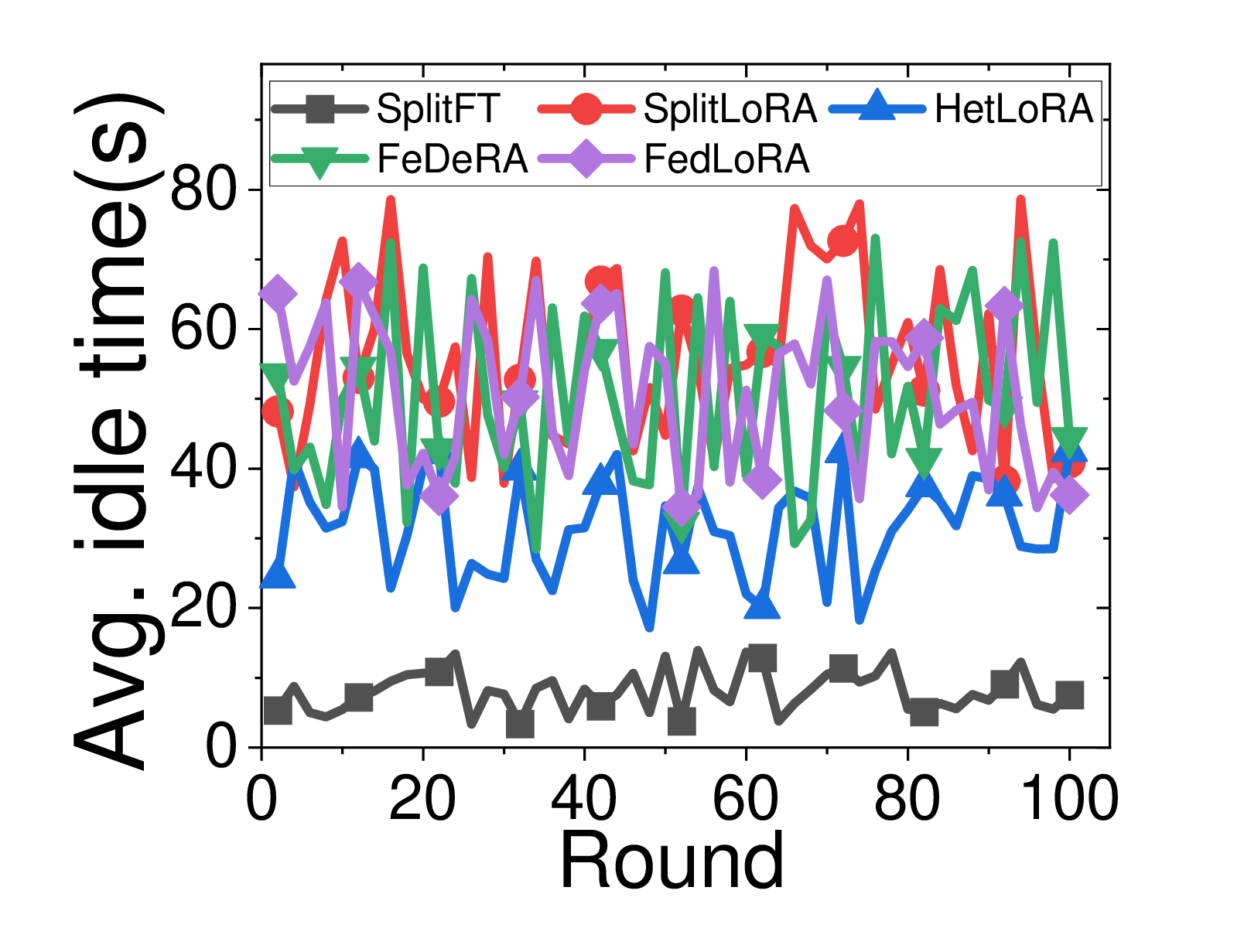}
    \label{fig:02QNLI_waiting_time}
}\quad 
\subfigure[QQP]
{
    \includegraphics[width=0.22\linewidth,height=3.3cm]{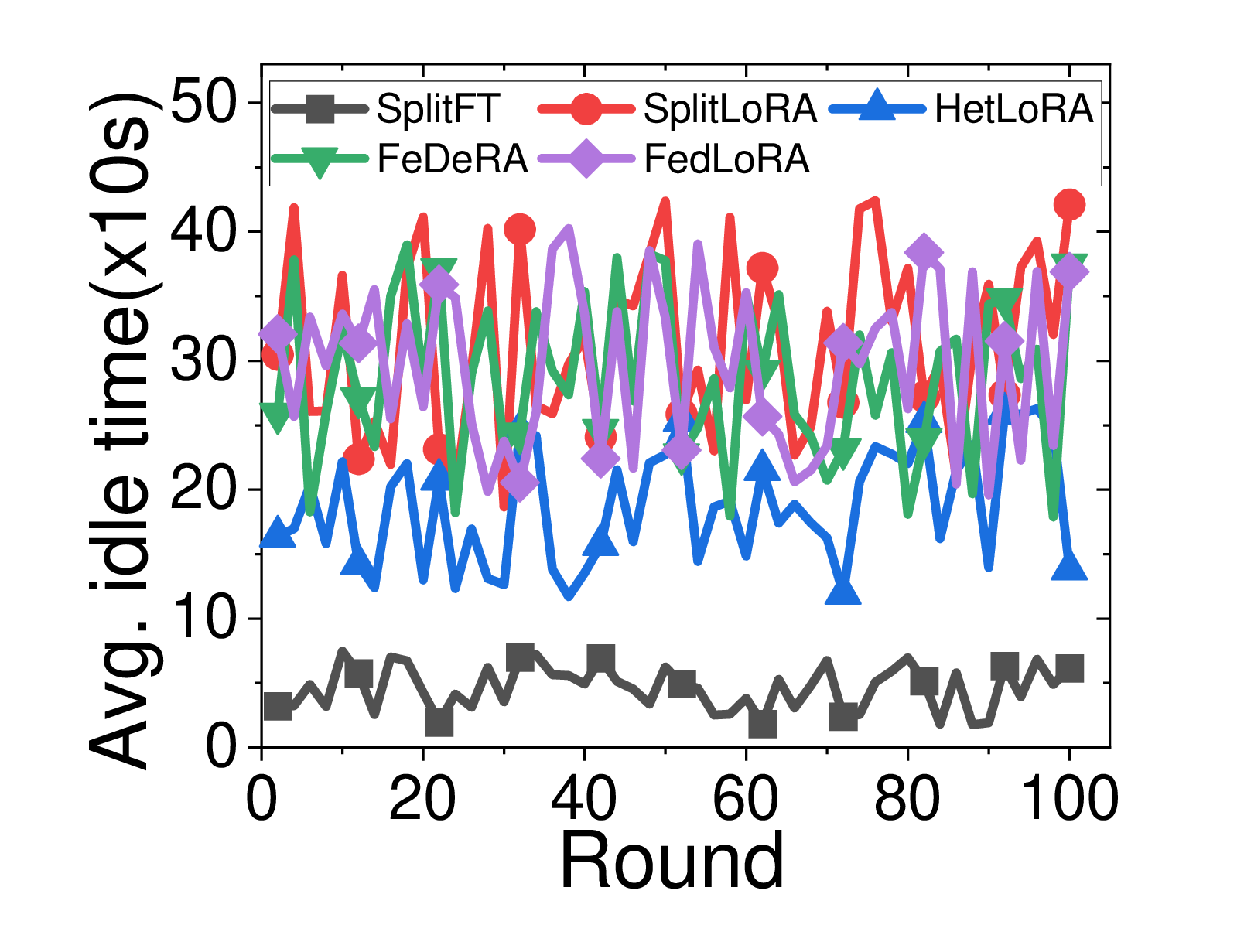}
    \label{fig:03QQP_waiting_time}
}\quad
\subfigure[MNLI]
{
    \includegraphics[width=0.22\linewidth,height=3.3cm]{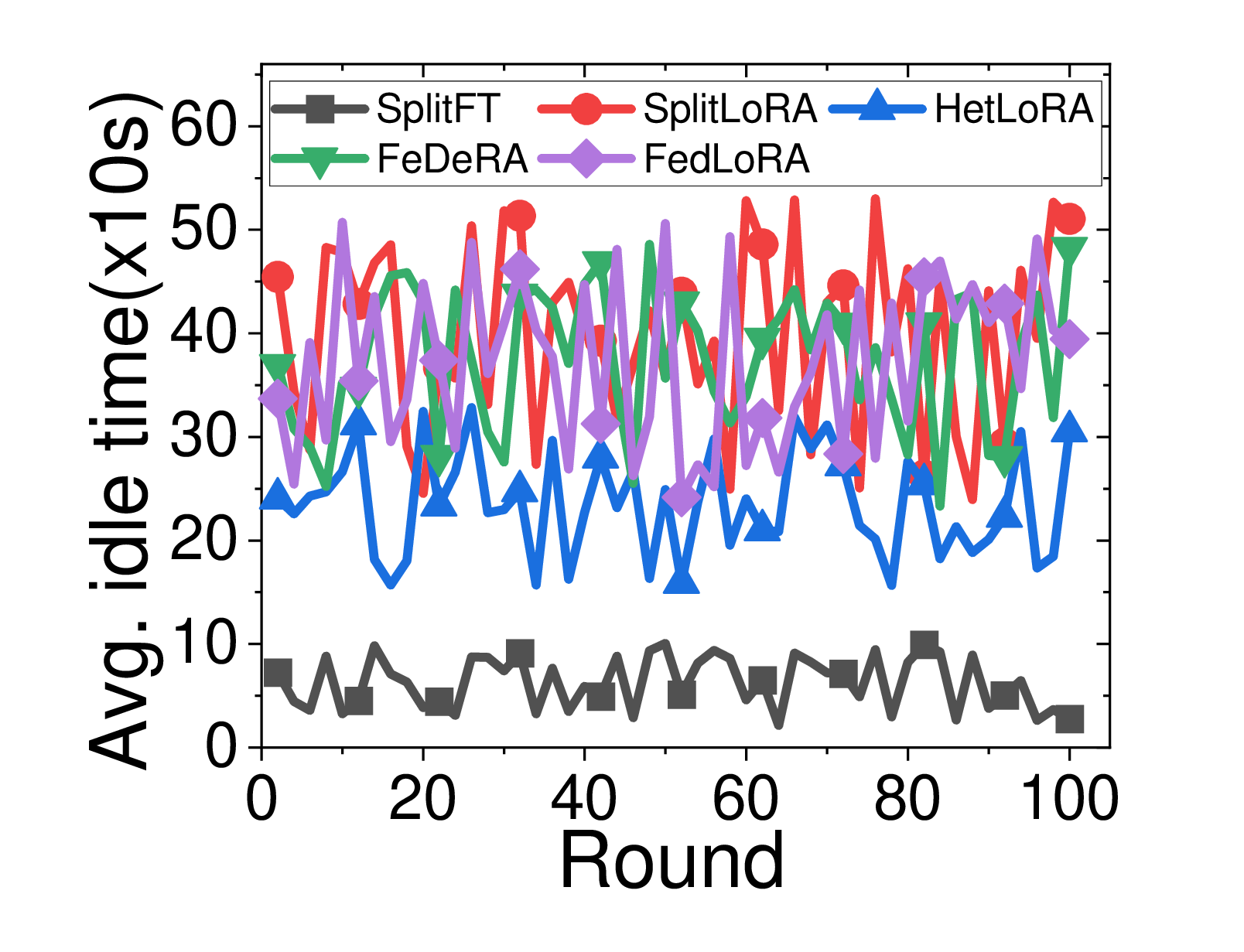}
    \label{fig:04MNLI_waiting_time}
}
\vspace{-0.3cm}
\caption {Average idle time of five approaches on the four datasets.}
\label{fig:waiting_time}
\vspace{-0.2cm}
\end{figure*}

\textbf{Experimental Parameters.}
By default, each set of experiments will run 100 aggregation rounds of the baselines (\ie, 100 epochs of the local dataset).
For fair comparison, the number of local rounds across all devices in \method would be equal to that in the baselines.
For SST-2, the batch size is set as 16, and the maximum sequence length of the input text is specified as 256. 
The batch size and max sequence length of other datasets (\ie, QNLI, QQP, and MNLI) are identical, which are set as 4 and 512, respectively.
To ensure fine-tuning performance, we adopt the AdamW optimizer \cite{loshchilov2017decoupled} with the learning rate of 5e-4, which decays according to a cosine scheduler, across all approaches.


\subsection{Overall Performance} \label{sec:overall_performance}
Firstly, we conduct a set of experiments on the four IID datasets to evaluate the performance of \method and the baselines.
The fine-tuning processes of five approaches are presented in Figure \ref{fig:time_acc_iid}.
By the results, all the approaches eventually achieve similar test accuracy on the four datasets, while \method achieves the fastest convergence.
For instance, by Figure \ref{fig:01SST_time_acc_iid}, for fine-tuning RoBERTa on SST-2, \method can separately speed up fine-tuning by about 1.65$\times$, 2.11$\times$, 2.53$\times$, and 2.64$\times$, compared to SplitLoRA, HetLoRA, FeDeRA, and FedLoRA.
Similarly, as illustrated in Figure \ref{fig:02QNLI_time_acc_iid}, \method takes 10,457s to achieve 91\% accuracy for fine-tuning RoBERTa on QNLI, while SplitLoRA, HetLoRA, FeDeRA, and FedLoRA consume 19,428s, 22,519s, 27,497s, and 29,547s, respectively.
Compared to FeDeRA and FedLoRA, HetLoRA enhances fine-tuning efficiency by assigning devices with appropriate LoRA ranks to deal with system heterogeneity.
Although SplitLoRA can alleviate computational burdens on devices to accelerate fine-tuning, its sequential execution bottleneck leads to substantial device idle time and introduces significant fine-tuning latency.
In addition, \method enables the system to achieve the fastest convergence by eliminating device idleness.
Specifically, for fine-tuning DeBERTaV3 on QQP, as shown in Figure \ref{fig:03QQP_time_acc_iid}, \method separately reduces the total fine-tuning time by about 39\%, 48\%, 59\%, and 61\%, compared to the baselines (\ie, SplitLoRA, HetLoRA, FeDeRA, and FedLoRA).
Moreover, by Figure \ref{fig:04MNLI_time_acc_iid}, \method takes 76,051s to achieve 85.6\% accuracy for fine-tuning DeBERTaV3 on MNLI, while SplitLoRA, HetLoRA, FeDeRA, and FedLoRA consume 137,988s, 175,711s, 218,163s, and 229,596s, respectively.
These results demonstrate the effectiveness of \method, which speeds up fine-tuning by confining the fine-tuning process exclusively to the LoRA layers on the PS.
These results demonstrate the advantage of \method in addressing system heterogeneity.

Secondly, to further evaluate the robustness of \method under statistical heterogeneity, we examine its performance under a highly non-IID setting.
We conduct a set of experiments on the four datasets with non-IID level $p$=10, and the results are presented in Figure \ref{fig:time_acc_noniid}. 
By the results, we observe that all the approaches maintain a similar convergence rate as that in the IID scenario, but suffer from varying degrees of accuracy degradation.
Besides, \method with the strategic feature selection process for feature patching and adaptive LoRA rank increment achieves the highest accuracy among these approaches.
For instance, as shown in Figure \ref{fig:01SST_time_acc_noniid}, \method achieves 94.34\% accuracy in 2,321s for fine-tuning RoBERTa on SST-2, while SplitLoRA, HetLoRA, FeDeRA, and FedLoRA take 3,935s, 4,761s, 5,885s, and 6,130s to reach the accuracy of 92.13\%, 92.73\%, 93.18\%, and 91.82\%, respectively.
Meanwhile, by Figure \ref{fig:02QNLI_time_acc_noniid}, for fine-tuning RoBERTa on QNLI, \method improves the final accuracy by about 3.34\%, 2.85\%, 1.89\%, and 3.71\%, compared to SplitLoRA, HetLoRA, FeDeRA, and FedLoRA, respectively.
Compared to approaches without considering statistical heterogeneity (\ie, SplitLoRA, HetLoRA, and FedLoRA), FeDeRA improves the final accuracy to a certain extent by initializing low-rank matrices with the results of performing singular value decomposition (SVD) on the pre-trained weight matrices, but still needs a lot of time to achieve convergence.
Under the heterogeneity restrictions, \method jointly develops effective model splitting and progressive feature patching, to improve fine-tuning efficiency and enhance final model accuracy.
Specifically, Figure \ref{fig:03QQP_time_acc_noniid} illustrates that \method separately improves the accuracy by about 5.04\%, 4.54\%, 4.11\%, and 6.62\% for fine-tuning DeBERTaV3 on QQP with the same time of 77,000s, compared to SplitLoRA, HetLoRA, FeDeRA, and FedLoRA.
Moreover, as shown in Figure \ref{fig:04MNLI_time_acc_noniid} for fine-tuning DeBERTaV3 on MNLI, \method separately speed up fine-tuning by about 1.79$\times$, 2.26$\times$, 2.73$\times$, and 2.98$\times$ with final accuracy improvement of 1.91\%, 1.44\%, 0.91\%, and 1.68\%, compared to the baselines (\ie, SplitLoRA, HetLoRA, FeDeRA, and FedLoRA).
These results demonstrate that \method is effective in tackling heterogeneity issues simultaneously.

\begin{figure*}[t]
\centering
\subfigure[SST-2]
{
    \includegraphics[width=0.22\linewidth,height=3.3cm]{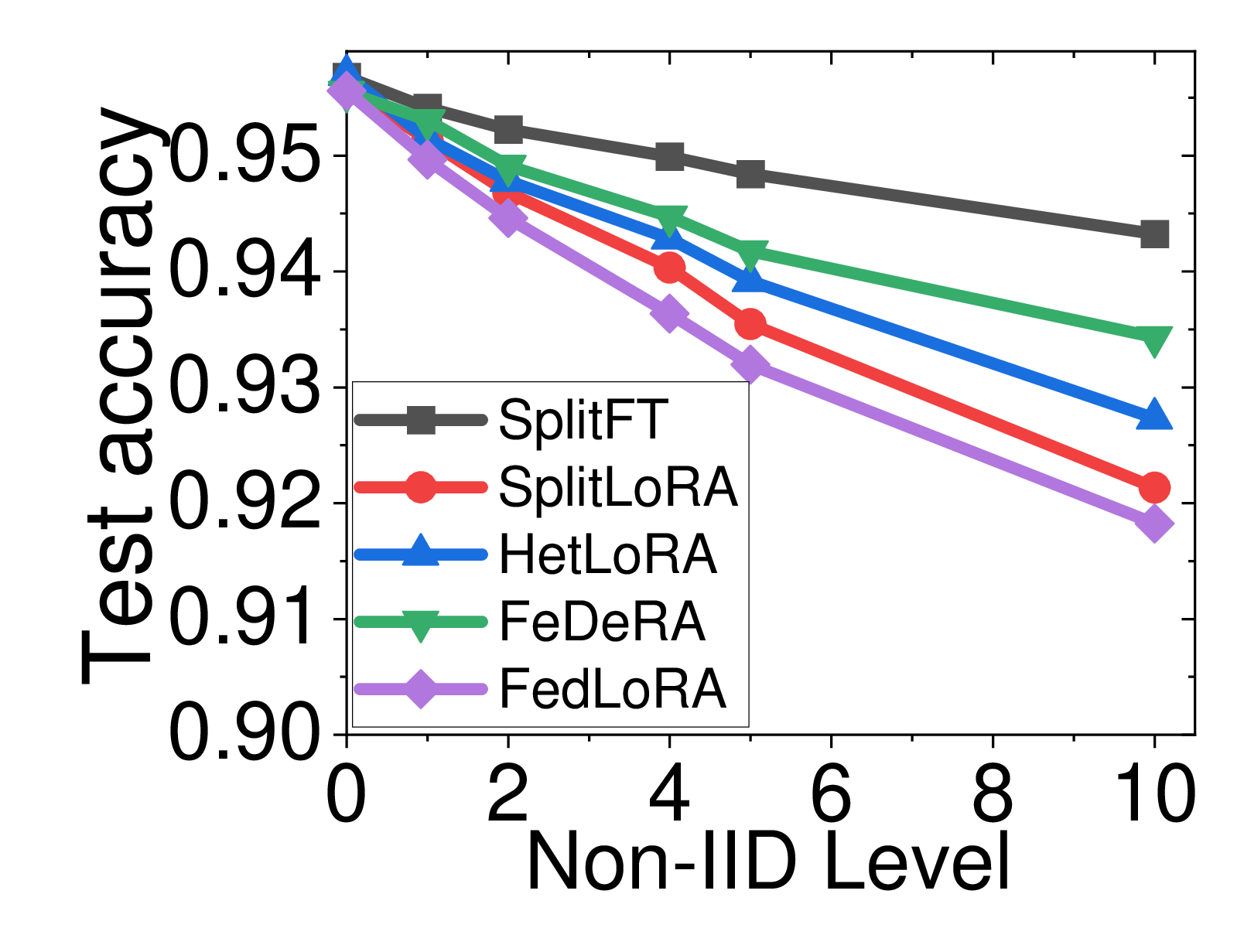}
    \label{fig:01SST_noniid_levels}
}\quad 
\subfigure[QNLI]
{
    \includegraphics[width=0.22\linewidth,height=3.3cm]{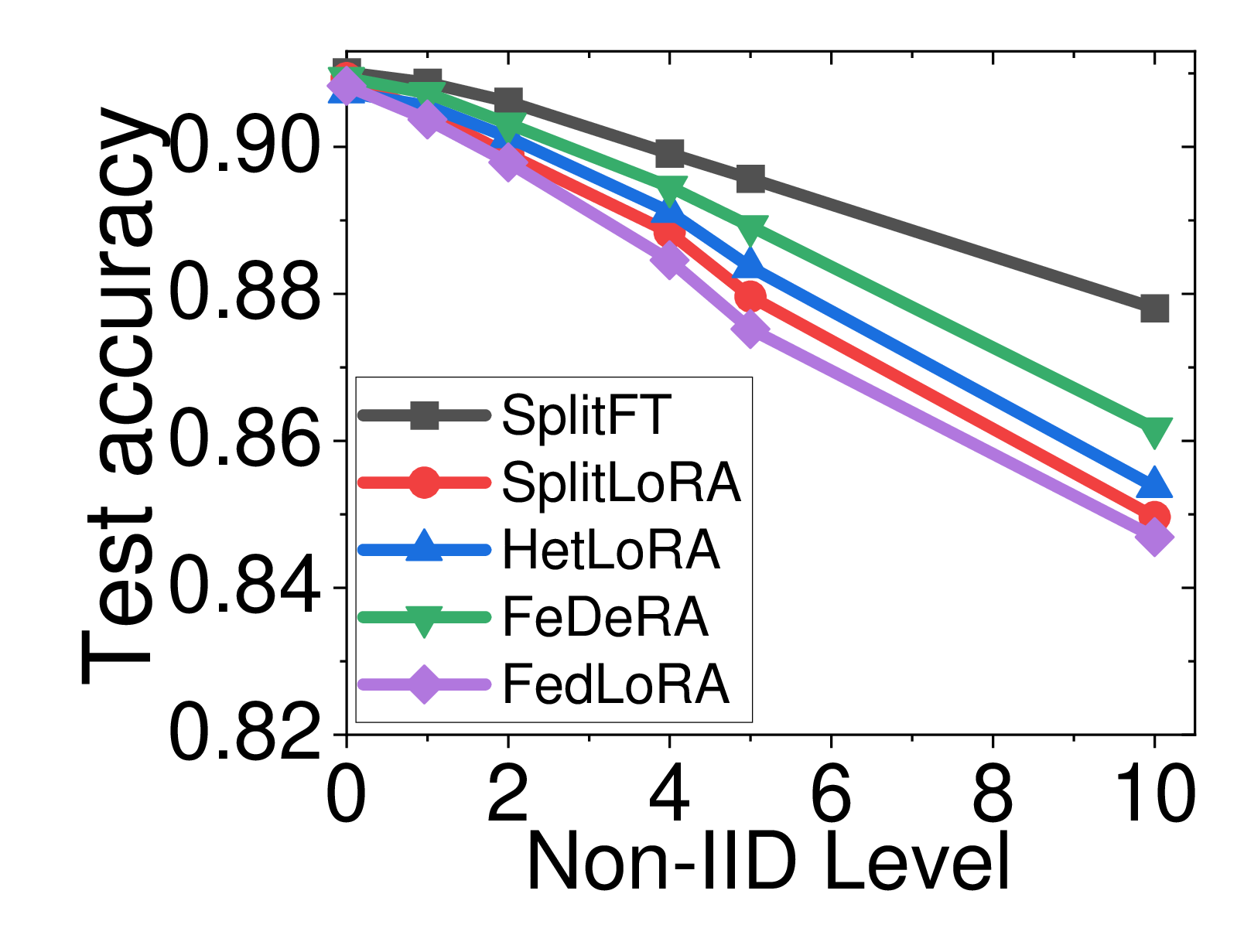}
    \label{fig:02QNLI_noniid_levels}
}\quad 
\subfigure[QQP]
{
\includegraphics[width=0.22\linewidth,height=3.3cm]{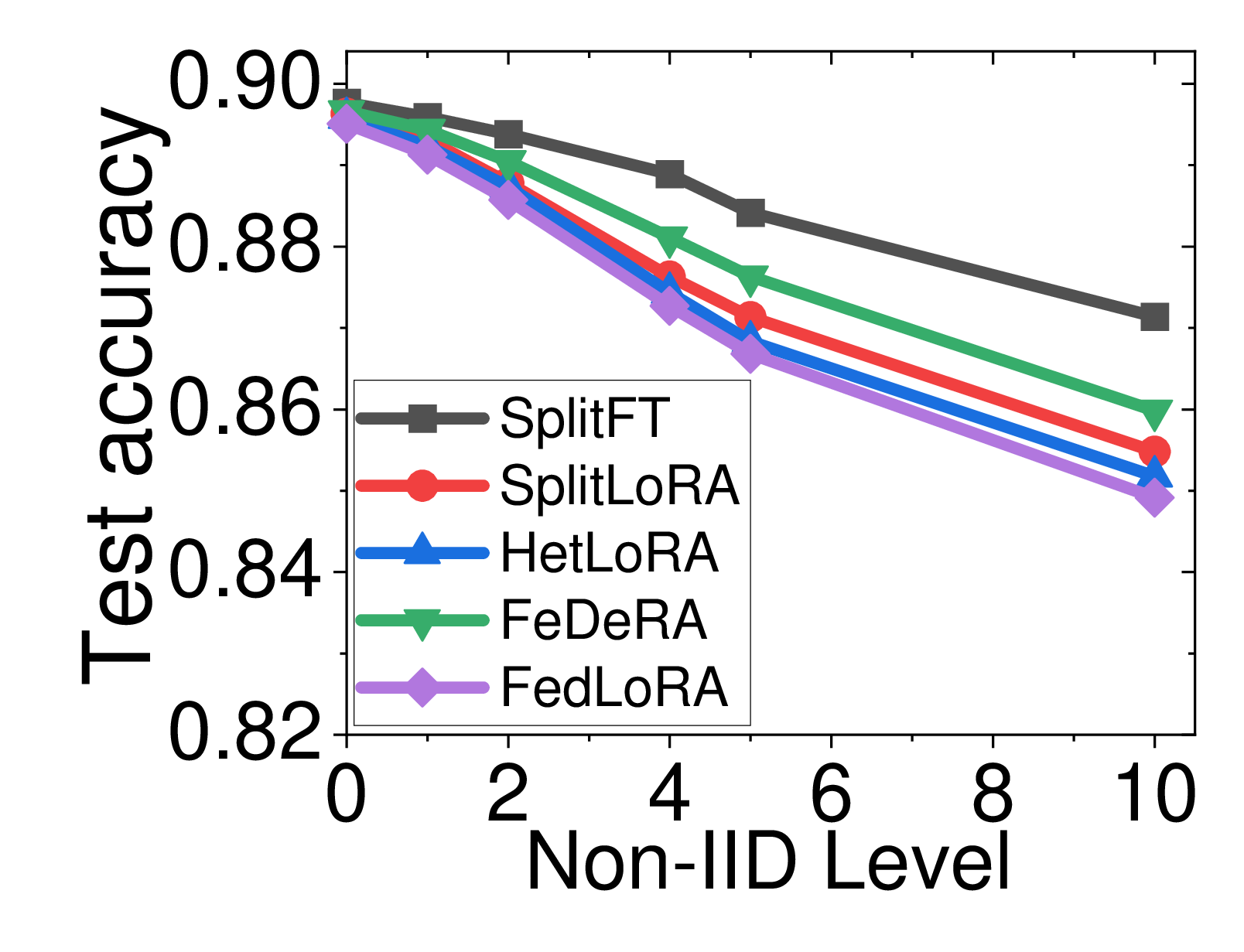}
    \label{fig:03QQP_noniid_levels}
}\quad
\subfigure[MNLI]
{
    \includegraphics[width=0.22\linewidth,height=3.3cm]{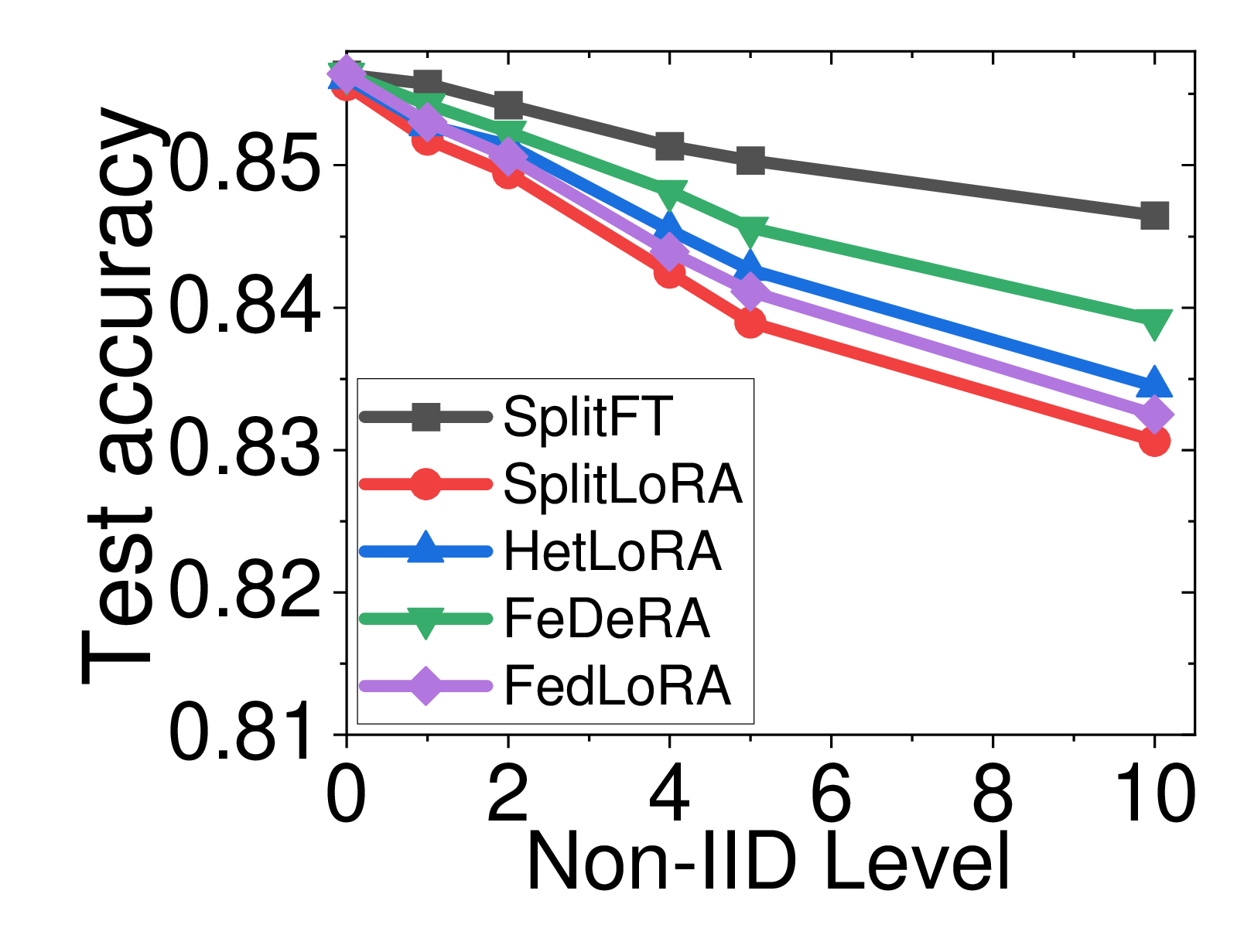}
    \label{fig:04MNLI_noniid_levels}
}
\vspace{-0.2cm}
\caption{Test accuracy varies with different non-IID levels.}
\label{fig:noniid_level}
\vspace{-0.2cm}
\end{figure*}

\begin{figure}[t]
\centering
\subfigure[IID]
{
    \includegraphics[width=0.45\linewidth,height=3.3cm]{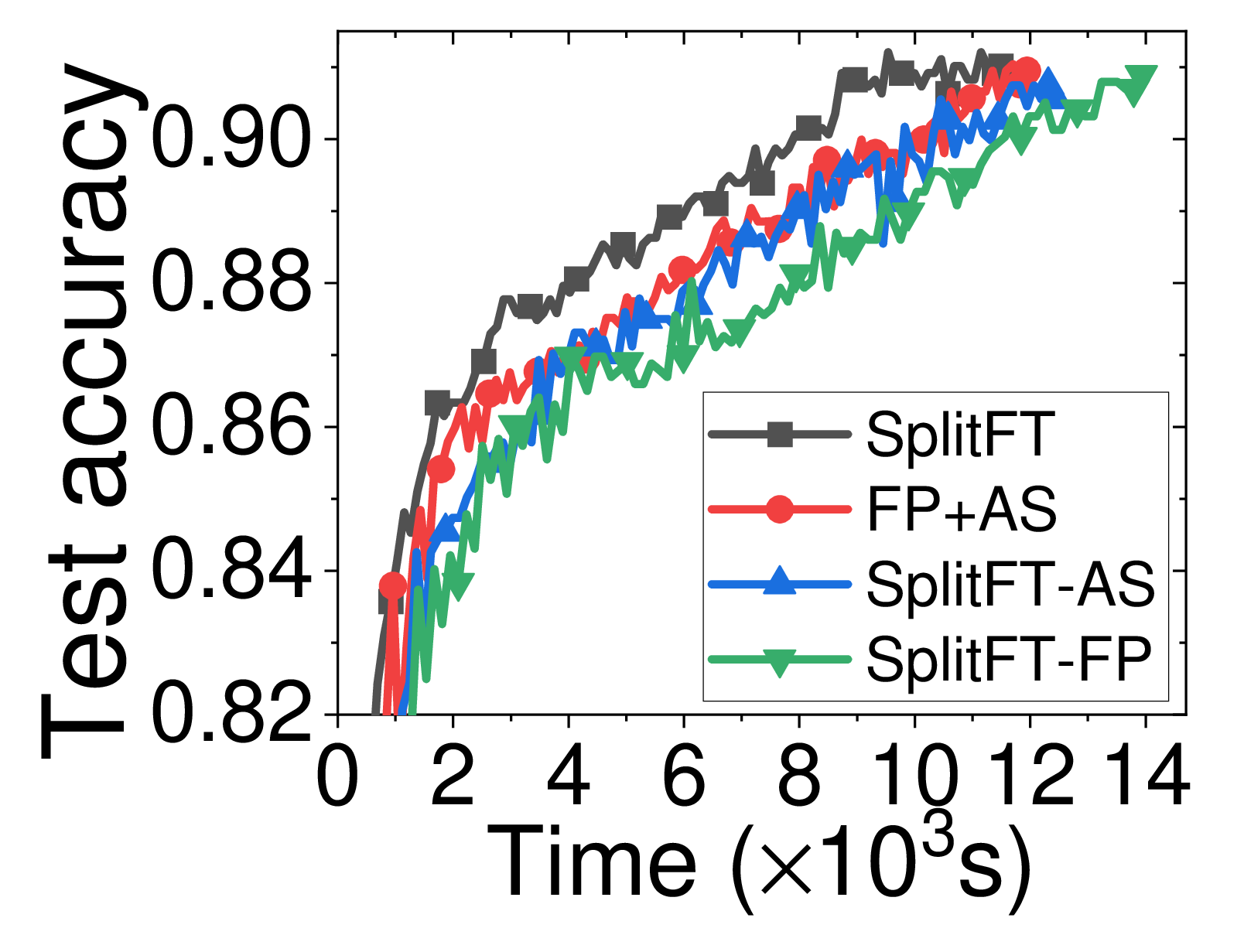}
    \label{fig:05QNLI_key_time_acc_IID}
}\quad
\subfigure[Non-IID]
{
    \includegraphics[width=0.45\linewidth,height=3.3cm]{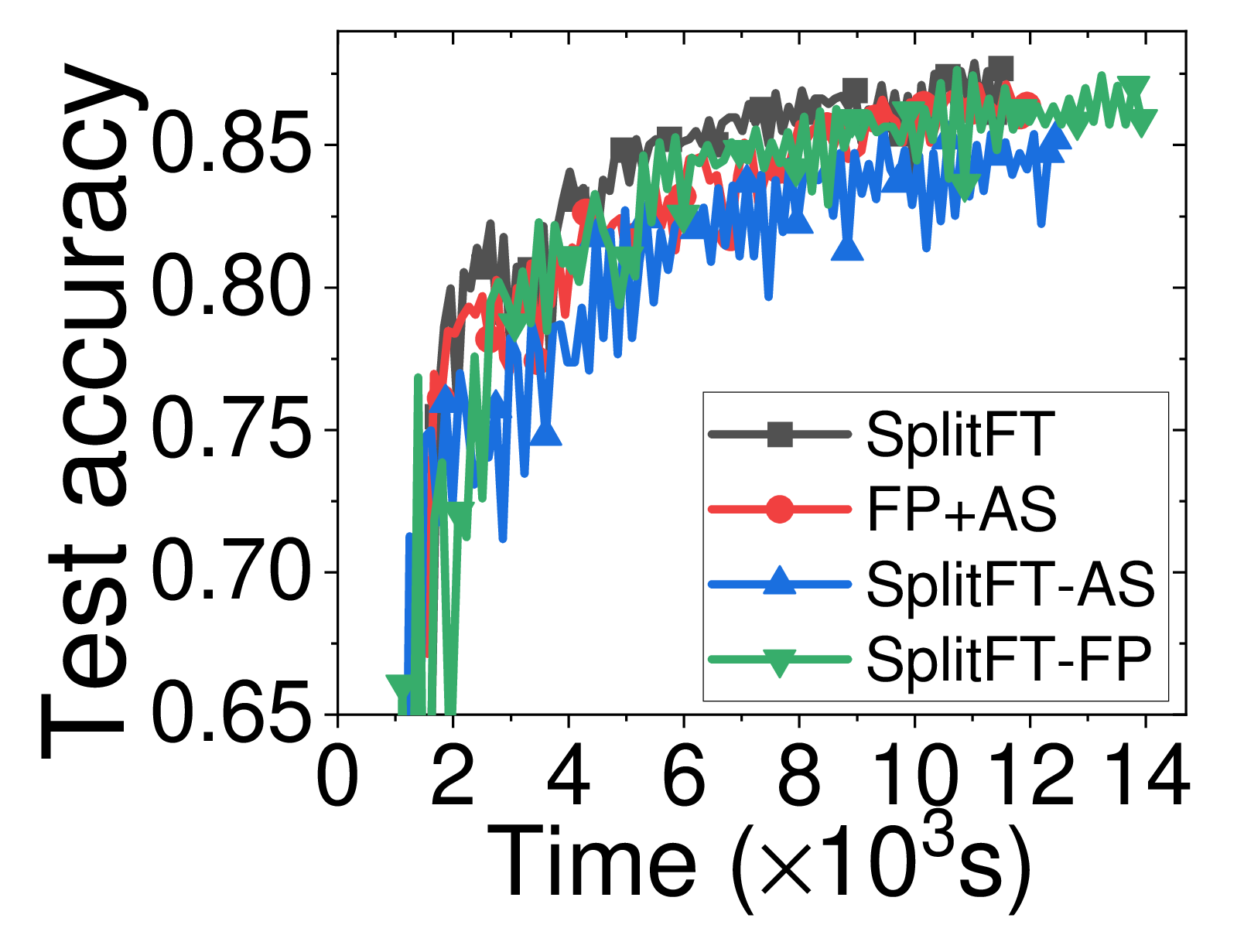}
    \label{fig:05QNLI_key_time_acc_nonIID}
}
\vspace{-0.3cm}
\caption{Effects of the adaptive splitting, feature selection, and LoRA configuration in \method.}
\label{fig:05key_strategies}
\vspace{-0.2cm}
\end{figure}

Finally, to further demonstrate the robustness of \method towards fine-tuning efficiency, we illustrate the average idle time across all devices of the five approaches on all datasets in Figure \ref{fig:waiting_time}.
The results show that \method, enabling devices to perform forward propagation continuously and upload features to the PS in rapid succession, always achieves the least device idleness.
For instance, as shown in Figure \ref{fig:01SST_waiting_time}, for fine-tuning RoBERTa on SST-2, the average idle time of \method is 2.7s in each round, while SplitLoRA, HetLoRA, FeDeRA, and FedLoRA incur idle times of 16.2s, 8.1s, 14.3s, and 14.6s, respectively.
In particular, the total average idle time of devices in SplitLoRA accounts for 47\% of the total fine-tuning time, while the proportions in \method, HetLoRA, FeDeRA, and FedLoRA are 13.1\%, 18.6\%, 24.7\%, and 24.4\%, respectively.
Besides, by Figure \ref{fig:02QNLI_waiting_time}, compared to SplitLoRA, HetLoRA, FeDeRA, and FedLoRA, \method reduces the average idle time to fine-tune RoBERTa on QNLI by about 86.7\%, 73.6\%, 84.2\%, and 84.6\%, respectively.
These approaches, without dealing with system heterogeneity (\ie, SplitLoRA, FeDeRA, and FedLoRA), lead to non-negligible waiting time, while HetLoRA, with appropriate LoRA rank adapting to heterogeneous devices, reduces the average idle time to a certain extent.
Furthermore, the sequential execution bottleneck of SplitLoRA results in a higher proportion of device idle time.
Notably, there is still some device idleness in \method since the devices need to wait for the adaptive splitting strategy and the latest LoRA layers corresponding to their bottom LLMs from the PS to move to the next local round.
Specifically, by Figure \ref{fig:03QQP_waiting_time}, \method reduces the average idle time for fine-tuning DeBERTaV3 on QQP by about 85.6\%, 75.3\%, 83.4\%, and 84.1\%, compared to SplitLoRA, HetLoRA, FeDeRA, and FedLoRA, respectively.
Moreover, by Figure \ref{fig:04MNLI_waiting_time}, the average idle time of \method is 62s for fine-tuning DeBERTaV3 on MNLI, while SplitLoRA, HetLoRA, FeDeRA, and FedLoRA incur an average idle time of 395s, 238s, 348s, and 352s, respectively.
In general, these results further demonstrate the effectiveness of \method and explain why \method achieves the fastest convergence among the baselines in Figures \ref{fig:time_acc_iid} and \ref{fig:time_acc_noniid}.
In general, these results illustrate that \method overcomes the challenge of system heterogeneity well, compared to existing methods.

\vspace{-0.1cm}
\subsection{Effect of Non-IID Levels}
To demonstrate the effectiveness of \method in handling non-IID data, we present the test accuracy of different approaches at varying non-IID levels in Figure \ref{fig:noniid_level}, in which the model accuracy of the five approaches on all the datasets decreases as the non-IID level increases.
However, \method consistently outperforms the other approaches on all the datasets.
SplitLoRA, HetLoRA, and FedLoRA, without dealing with statistical heterogeneity, exhibit the lowest model accuracy on non-IID datasets.
To tackle statistical heterogeneity, FeDeRA, which initializes low-rank matrices with the results of performing singular value decomposition (SVD) on the pre-trained weight matrices, mitigates the impact of non-IID data on fine-tuning to some extent.
Specifically, as illustrated in Figure \ref{fig:01SST_noniid_levels}, \method can achieve the improvement of accuracy by about 2.40\%, 1.74\%, 1.25\%, and 2.74\% on SST-2 with non-IID level of $p$=10, compared to the baselines (\ie, SplitLoRA, HetLoRA, FeDeRA, and FedLoRA).
Notably, by Figure \ref{fig:02QNLI_noniid_levels}, with non-IID level of $p$=10 on QNLI, \method and FeDeRA achieve 87.81\% and 86.17\% accuracy, while SplitLoRA, HetLoRA, and FedLoRA achieve 84.96\%, 85.37\%, and 84.68\% accuracy, respectively.
Besides, as shown in Figure \ref{fig:03QQP_noniid_levels}, while transitioning from IID to non-IID level of $p$=10 on QQP, \method and FeDeRA suffer from 1.98\% and 3.87\% loss in accuracy, while the accuracy loss of SplitLoRA, HetLoRA, and FedLoRA is 4.63\%, 4.72\%, and 4.86\%, respectively.
Moreover, by Figure \ref{fig:04MNLI_noniid_levels}, with the non-IID level of $p$=10 on MNLI, \method achieves 84.65\% accuracy, while SplitLoRA, HetLoRA, FeDeRA, and FedLoRA achieve 83.06\%, 83.43\%, 83.91\%, and 83.24\% accuracy, respectively.
Collectively, these results further demonstrate that \method consistently outperforms all baselines across datasets and non-IID levels, showing superior robustness to statistical heterogeneity.

\begin{figure}[t]
\centering
\subfigure[Completion Time]
{
    \includegraphics[width=0.45\linewidth,height=3.3cm]{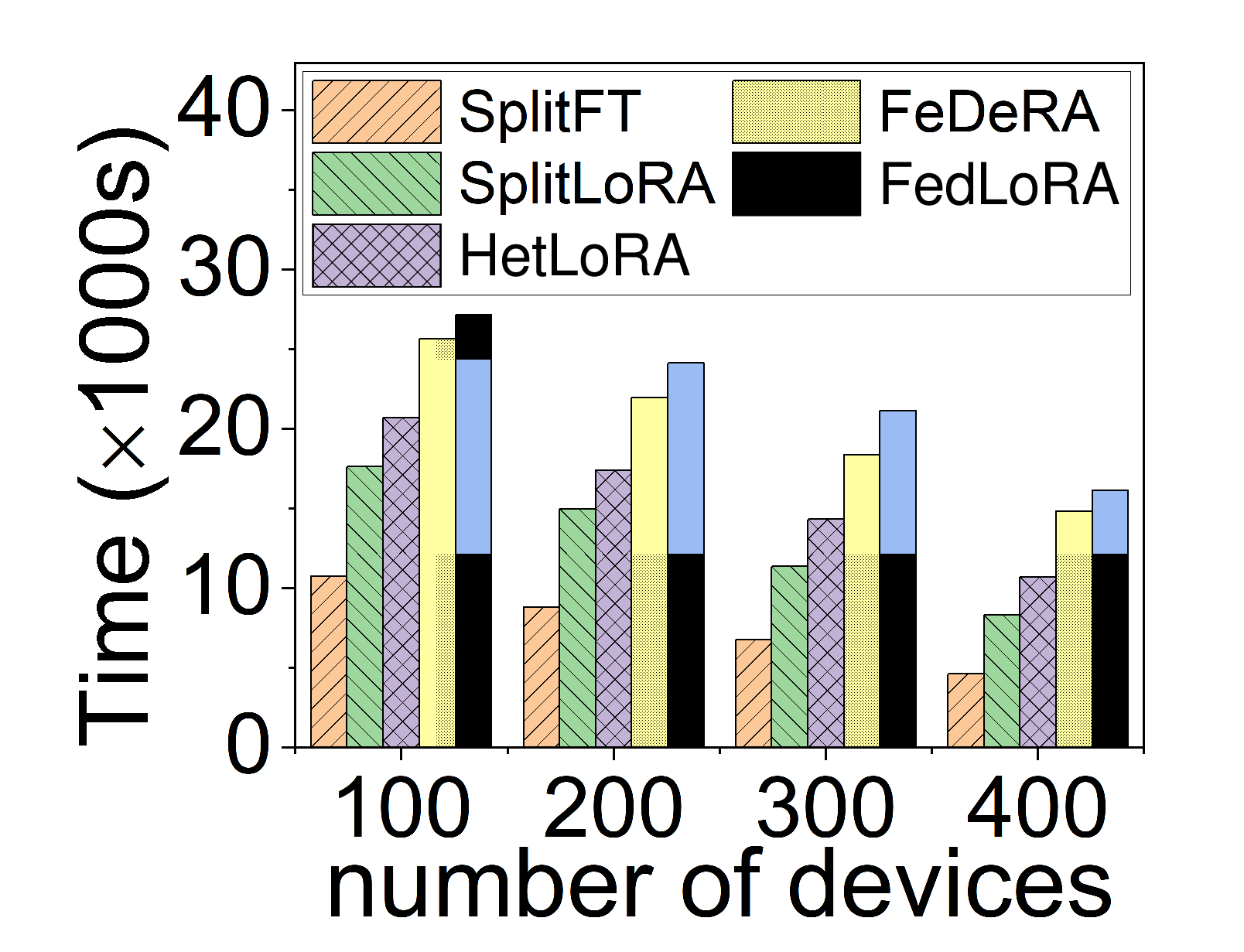}
    \label{fig:06QNLI_scales_time}
}\quad
\subfigure[Fine-tuning Process]
{
    \includegraphics[width=0.45\linewidth,height=3.3cm]{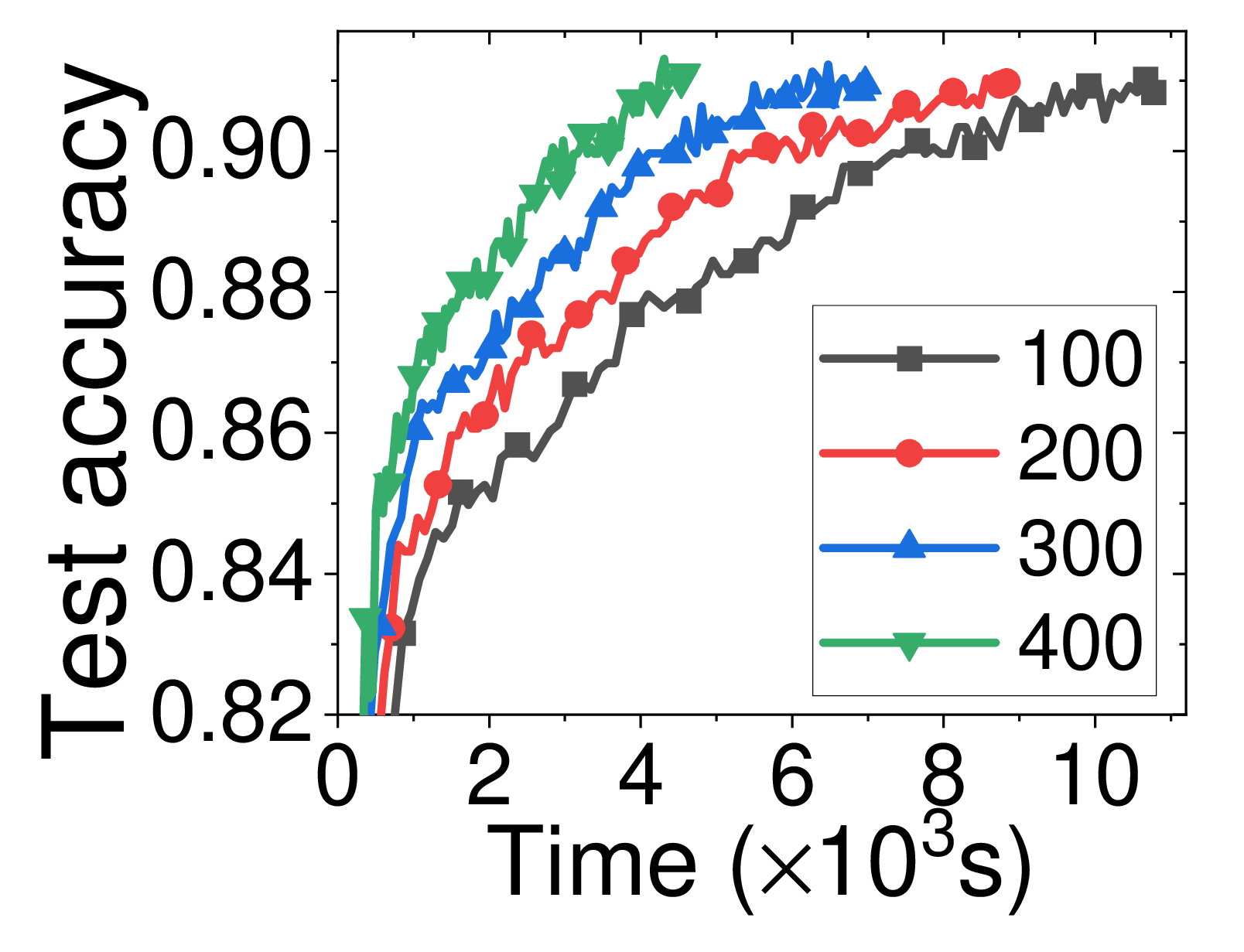}
    \label{fig:06QNLI_scales_time_acc_IID}
}
\vspace{-0.3cm}
\caption{Performance comparison with different number of devices.}
\label{fig:scales}
\end{figure}

\subsection{Effect of Key Strategies}
There are three key modules, \ie, adaptive splitting, feature selection, and LoRA Configuration, in \method to enhance the performance together.
Herein, we conduct several sets of experiments for fine-tuning RoBERTa on QNLI with the IID distribution ($p$=0) and non-IID distribution ($p$=10) to evaluate the effectiveness of these three critical modules.
Firstly, we adopt the identical and fixed split layer in \method, which selectively patches features from the same layers (denoted as \method-FP), as the baseline to illustrate the effectiveness of \method in improving fine-tuning efficiency.
Secondly, we adopt the \method without feature selection and progressive feature patching, which only adjusts the split layer for each device adaptively (denoted as \method-AS), as the baseline to illustrate the advantage of \method in handling statistical heterogeneity.
Thirdly, we further adopt the \method with adaptive splitting and feature selection (denoted as FP+AS) as the baseline.
To demonstrate the effectiveness of dynamic LoRA configuration, these baselines all configure the fixed and identical ranks for each LoRA layer, in which the average ranks of the LoRA levels are consistent with those in \method for fair comparison.
The results are illustrated in Figure \ref{fig:05key_strategies}, in which \method converges faster than \method-FP and achieves higher accuracy than \method-AS.
Concretely, by Figure \ref{fig:05QNLI_key_time_acc_IID}, \method-AS reduces the total fine-tuning time by about 11\%, compared to \method-FP.
As shown in Figure \ref{fig:05QNLI_key_time_acc_nonIID}, \method-FP improves the final accuracy by about 1.96\%, compared to \method-AS.
This is because the fixed split layer for heterogeneous devices cannot fully leverage the computing capacity of devices, leading to low fine-tuning efficiency, while the updating of LoRA layers without feature selection and patching suffers from accuracy loss under non-IID data.
Besides, \method speeds up fine-tuning by about 1.06$\times$, 1.1$\times$, and 1.22$\times$ with the accuracy improvement of 1.43\%, 3.04\%, and 1.51\%, compared to FP+AS, \method-AS, and \method-FP, respectively.
The dynamic LoRA configuration helps \method to enhance the fine-tuning performance.
In general, the results illustrate the effectiveness of adaptive splitting, feature selection, and LoRA configuration modules in \method.

\vspace{-0.15cm}
\subsection{Effect of System Scales}
\vspace{-0.05cm}
In this section, to demonstrate the robustness of \method, we evaluate the performance of five approaches with different scales of participating devices.
We conduct several sets of experiments for fine-tuning RoBERTa on QNLI with four scales (\eg, 100, 200, 300, 400) through extensive simulation experiments, which are conducted on an AMAX deep learning workstation equipped with an Intel(R) Xeon(R) Platinum 8360Y CPU @ 2.40GHz, four NVIDIA A100 80GB PCIe, and 503 GiB of RAM.
The results of completion time to achieve 91\% accuracy for these approaches are presented in Figure \ref{fig:06QNLI_scales_time}, while the fine-tuning processes of different scales for \method are illustrated in Figure \ref{fig:06QNLI_scales_time_acc_IID}.
As the number of participating devices increases, all approaches achieve faster convergence, and SplitFT maintains the fastest convergence.
The reason is that the number of samples on a device is limited, and more devices contribute more local data for fine-tuning in each round, thus speeding up fine-tuning.
For instance, \method with 400 devices reduces the total fine-tuning time by about 34\%, 48\%, and 57\%, compared to \method with 300, 200, and 100 devices, respectively.
In addition, \method also achieves a speedup of 1.63$\times$$\sim$3.49$\times$ to reach the target accuracy, compared to the baselines (\ie, SplitLoRA, HetLoRA, FeDeRA, and FedLoRA) regarding the different scales of participating devices.
These results further illustrate the robustness and advantage of \method.

%% file: contents/works.tex

\subsection{Fine-tuning of LLMs}

Fine-tuning pre-trained LLMs on downstream tasks has been widely adopted to provide customized services.
However, full-parameter fine-tuning incurs considerable computing and memory overhead due to the large number of model parameters.
To alleviate these burdens, recent studies have focused on parameter-efficient fine-tuning (PEFT) \cite{houlsby2019parameter, hu2021lora, li2021prefix, karimi2021compacter, zaken2021bitfit, liu2022p, he2022towards,ding2023parameter,mao2022unipelt}, particularly Adapter Tuning \cite{houlsby2019parameter, karimi2021compacter, pfeiffer2020adapterhub} and LoRA \cite{hu2021lora, hayou2024lora, kopiczko2024vera}.
Specifically, Adapter Tuning inserts lightweight trainable modules into transformer layers and updates the newly introduced parameters while keeping the pre-trained LLM frozen.
Compacter \cite{karimi2021compacter} further reduces the number of trainable parameters in adapter modules through low-rank parameterization, while AdapterFusion \cite{pfeiffer2021adapterfusion} enhances downstream task performance by combining knowledge from multiple task-specific adapters.
In comparison, LoRA represents weight updates with trainable low-rank matrices, which can be merged into the pre-trained weight matrices after fine-tuning without introducing additional inference latency.
Besides, to improve fine-tuning performance with a limited number of trainable parameters, AdaLoRA \cite{zhang2023adalora} adaptively allocates the parameter budget according to the importance of different weight matrices, while DoRA \cite{liu2024dora} decomposes pre-trained weights into magnitude and direction to enhance the learning capacity and training stability of LoRA.

Furthermore, given the varying contributions of different model layers to downstream task adaptation, several studies investigate selective fine-tuning to further alleviate computing and memory burdens.
Specifically, AdapterDrop \cite{ruckle2021adapterdrop} selectively removes adapters from lower transformer layers with marginal performance degradation.
PockEngine \cite{zhu2023pockengine} selectively updates important model parameters through sparse backward propagation, while LISA \cite{pan2024lisa} dynamically selects a subset of model layers for parameter updates to improve memory efficiency.
These studies demonstrate the potential of selective fine-tuning and adaptive parameter configuration in balancing resource consumption and model accuracy, providing insights into the design of SplitFT.


\subsection{Federated Fine-tuning of LLMs}
Providing customized services with LLMs often requires fine-tuning on user-specific or domain-specific data, while collecting such data from distributed devices raises significant privacy concerns.
To this end, federated fine-tuning \cite{lin2021fednlp, cai2023federated, xu2024fwdllm, woisetschlager2024federated, yao2025efficient} enables devices to collaboratively fine-tune LLMs on their local datasets without sharing raw data.
To alleviate the considerable resource burdens of conventional federated fine-tuning, recent efforts \cite{zhang2023fedpetuning, zhang2022federated, babakniya2023slora, bai2024federated, yan2024federa, wang2024flora, cho2023heterogeneous} integrate PEFT into federated learning to reduce computing, memory, and communication overhead.
However, system heterogeneity leads to diverse local fine-tuning speeds, while statistical heterogeneity may cause local model updates to deviate from the global optimization direction.
To further address heterogeneity issues, HetLoRA \cite{cho2023heterogeneous} assigns appropriate LoRA ranks to devices with diverse resource capacities, while FeDeRA \cite{yan2024federa} initializes low-rank matrices through weight decomposition to mitigate the impact of statistical heterogeneity.
Besides, FwdLLM \cite{xu2024fwdllm} eliminates on-device backward propagation by estimating gradients through perturbed inferences.

Nevertheless, these approaches still require each device to load the entire pre-trained LLM into memory and perform forward propagation through all model layers, limiting their applicability to resource-constrained devices.
To overcome this limitation, recent efforts \cite{lin2024splitlora, zhang2025splitllm, lin2025hsplitlora} integrate split learning into LLM fine-tuning to offload a substantial portion of the fine-tuning workload from devices to servers.
Specifically, SplitLoRA \cite{lin2024splitlora} splits the entire LLM into two sub-LLMs to alleviate computing and memory burdens on devices.
SplitLLM \cite{zhang2025splitllm} further introduces hierarchical model splitting to alleviate communication congestion and memory pressure on the server.
Considering system heterogeneity, HSplitLoRA \cite{lin2025hsplitlora} adaptively determines split layers and LoRA ranks according to the computing capacities of heterogeneous devices.
However, despite reducing on-device resource consumption, these approaches still require devices to wait for server-side gradients before performing backward propagation and proceeding to the next iteration.
Such a forward-backward dependency restricts device-server pipeline parallelism, resulting in considerable device idle time.
Although Han \etal \cite{han2021accelerating} employ locally generated losses in SFL to decouple device-side and server-side updates, the devices still suffer from the computing and memory overhead of backward propagation.
Different from these approaches, SplitFT removes on-device backward propagation and confines parameter updates to the PS, enabling devices to continuously generate and upload features, thereby improving fine-tuning efficiency.

%% file: contents/conclusion.tex
In this paper, we propose a novel split federated fine-tuning framework, named \method, which confines the fine-tuning process exclusively to the LoRA layers on the PS.
Without on-device backward propagation, \method improves the parallelism of the device-server pipeline and drastically reduces overall fine-tuning latency.
Under the heterogeneity restriction, \method is designed to jointly develop effective model splitting and progressive feature patching, so as to improve fine-tuning efficiency and enhance final model accuracy simultaneously.
Meanwhile, \method implements a dynamic rank allocation scheme to adapt the capacity of LoRA layers during progressive feature patching, further improving fine-tuning performance.
The performance of \method is evaluated through a physical platform with a total of 80 NVIDIA Jetson devices.
The experimental results show that \method accelerates the fine-tuning process by 1.65$\times$ to 2.98$\times$ and improves final model accuracy by 1.9\% to 3.7\% under heterogeneous scenarios, compared to the baselines.

Although \method has demonstrated significant success in addressing heterogeneity issues and achieved high performance of fine-tuning LLMs, concerns regarding the consumption of network traffic still persist.
The network traffic consumption of split federated fine-tuning approaches is greater than that of federated fine-tuning approaches, since devices in \method transmit many features to the PS frequently, while devices only exchange the LoRA layers with the PS in FedLoRA.
\method masks the transmission delay between devices and the PS by eliminating on-device backward propagation to speed up fine-tuning, and we would pay more attention to reducing the network traffic in split federated fine-tuning by integrating the existing feature compression approaches to further improve the fine-tuning efficiency.
Besides, the PS tends to become a system bottleneck as the number of participating devices increases in \method.
To address this limitation, future work will focus on extending split federated fine-tuning to support massive devices.


